\documentclass[10pt,logo,copyright]{nvidiatechreport}

\PassOptionsToPackage{numbers,compress}{natbib}
\usepackage{natbib}

\usepackage[utf8]{inputenc}
\usepackage[T1]{fontenc}
\usepackage{hyperref}
\definecolor{nvidiagreen}{HTML}{76B900}
\hypersetup{colorlinks=true,linkcolor=black,citecolor=black,urlcolor=nvidiagreen,hypertexnames=false}%
\usepackage{url}
\usepackage{booktabs}
\usepackage{longtable}
\usepackage{amsmath}
\usepackage{amsfonts}
\usepackage{amssymb}
\usepackage{tabularx}
\usepackage{multirow}
\usepackage{float}
\usepackage{graphicx}
\usepackage{adjustbox}
\usepackage{caption}
\usepackage{titletoc}
\usepackage[table]{xcolor}
\usepackage{authblk}
\definecolor{tlpGain}{HTML}{76B900}
\definecolor{tlpLoss}{HTML}{616161}

\usepackage{tikz}
\usepackage{subcaption}
\usepackage{wrapfig}
\usetikzlibrary{arrows.meta,positioning,calc,decorations.pathreplacing,fit}
\usepackage{pifont}
\usepackage{microtype}
\newcommand{\keepwithnext}[1]{\par\begingroup\dimen0=\pagegoal\advance\dimen0-\pagetotal
  \ifdim\dimen0<#1\relax\ifdim\dimen0>0pt\newpage\fi\fi\endgroup}
\makeatletter
\newcommand{\checkfloatsbeforereferences}{\ifx\@deferlist\@empty\else\@latex@warning@no@line{A main-text float is deferred past the references}\fi}
\makeatother

\makeatletter
\newcommand{\taskspan}[2]{%
  \multirow{#1}{*}{%
    \begin{tikzpicture}[baseline=(current bounding box.center)]
      \pgfmathsetlengthmacro{\groupheight}{#1*(\ht\@arstrutbox+\dp\@arstrutbox)-1pt}
      \pgfmathsetlengthmacro{\groupmid}{0.5*\groupheight}
      \draw[black!45,line width=0.3pt]
        (2pt,0) -- (0,0) -- (0,\groupheight) -- (2pt,\groupheight);
      \node[rotate=90,inner sep=0pt] at (-4pt,\groupmid) {\textit{#2}};
    \end{tikzpicture}%
  }%
}
\makeatother

\newcommand{\mU}{\mathbf{U}}

\newcommand{\mB}{\mathbf{B}}
\newcommand{\mP}{\mathbf{P}}

\newcommand{\mA}{\mathbf{A}}

\newcommand{\mW}{\mathbf{W}}
\newcommand{\vx}{\mathbf{x}}

\newcommand{\ve}{\mathbf{e}}
\newcommand{\vh}{\mathbf{h}}

\newcommand{\vp}{\mathbf{p}}

\newcommand{\gD}{\mathcal{D}}

\newcommand{\sR}{\mathbb{R}}

\newcommand{\tlp}{TLP}
\newcommand{\tlpkumo}{\mbox{$\text{TLP}_{\text{KumoL}}^{\text{Nemotron3}}$}}
\newcommand{\tlptabicl}{\mbox{$\text{TLP}_{\text{TabICLv2}}^{\text{Qwen3}}$}}

\newcommand\blfootnote[1]{
    \begingroup
    \renewcommand\thefootnote{}\footnote{#1}
    \addtocounter{footnote}{-1}
    \endgroup
}

\definecolor{prompttemplate}{HTML}{8C8C8C}
\definecolor{prompttable}{HTML}{9A6700}
\definecolor{promptcolumns}{HTML}{2E7D32}
\definecolor{promptrow}{HTML}{00838F}
\definecolor{promptlegend}{HTML}{6A3D9A}
\definecolor{promptverdict}{HTML}{4A6582}
\definecolor{promptinstruction}{HTML}{262626}
\definecolor{promptcue}{HTML}{000000}
\definecolor{prompttoken}{HTML}{5E9400}
\definecolor{promptverdicttoken}{HTML}{616161}
\newcommand{\promptchip}[2]{{\setlength{\fboxsep}{0.6pt}\colorbox{#1}{\textcolor{white}{\normalfont\bfseries #2}}}}
\DeclareRobustCommand{\promptslot}[1]{\ifx V#1\promptchip{promptverdicttoken}{V}\else\promptchip{prompttoken}{#1}\fi}
\newcommand{\promptkey}{Colors mark the blocks, namely the \textcolor{prompttemplate}{chat template}, the
\textcolor{prompttable}{table text}, the \textcolor{promptcolumns}{columns}, the
\textcolor{promptrow}{query row}, the \textcolor{promptlegend}{class-to-answer-letter mapping}, the
\textcolor{promptverdict}{statistical verdict} and the instruction, before the answer cue.
Lines are broken for display after the column header and each column's tokens and before the
query row, the statistical verdict and the instruction, where the prompt has one space.}


\title{Tabular-Language Predictor: Empowering LLMs with Tabular In-Context Learning}

\author[2]{Vignesh Kothapalli\textsuperscript{*}}
\author[1]{Vid Kocijan}
\author[1]{Abdullah Alchihabi}
\author[1]{Aaron Zolnai-Lucas}
\author[2]{Rishabh Ranjan}
\author[1]{Myunghwan Kim}
\author[1]{Matthias Fey}
\author[1,2]{Jure Leskovec}
\affil[1]{NVIDIA}
\affil[2]{Stanford University}

\begin{abstract}

Prediction on tabular data is seldom restricted to the table alone. Often it is domain specific information, such as expert domain knowledge, table, column, and task description, that provides valuable signal and complements the tabular data.
However, existing models either rely solely on identifying statistical patterns in the data or attempt to combine the external information with the table by serializing its rows into text. 
Here we introduce Tabular-Language Predictor (\tlp{}), a novel multimodal
model that combines the statistical understanding from native tabular data with reasoning over external textual information. 
\tlp{} uses a tabular encoder to generate query row embeddings, projects them into the
LLM input space, and conditions them on external textual information for making predictions. We develop a
synthetic alignment recipe for end-end training of \tlp{} by pairing synthetic tables with textual descriptions
and labeling rules. In an evaluation on 31 classification tasks, TLP consistently reduces error relative to both
its tabular encoder and language/decision model components, outperforming them on context sizes ranging from 2 to
8,192 rows. At binary classification with smaller context sizes (under 32 context rows) \tlp{} offers a 10-20\%
relative AUROC lift compared to the LLM- or TFM-based approach, with individual
tasks seeing over 50\% lift. Finally, we demonstrate a collection of novel model capabilities that existing
TFMs do not exhibit, such as prediction on unseen classes and utilizing query-specific
textual information. Overall, this work points to an exciting path forward for tabular prediction by combining
statistical patterns in structured data with semantic understanding, world knowledge, and domain-specific
information.
\end{abstract}

\begin{document}
\maketitle
\blfootnote{* Work done during internship at NVIDIA.}
\suppressfloats[t]

\section{Introduction}

\begin{figure}[t]
\normalcolor
\centering
\includegraphics[width=\linewidth]{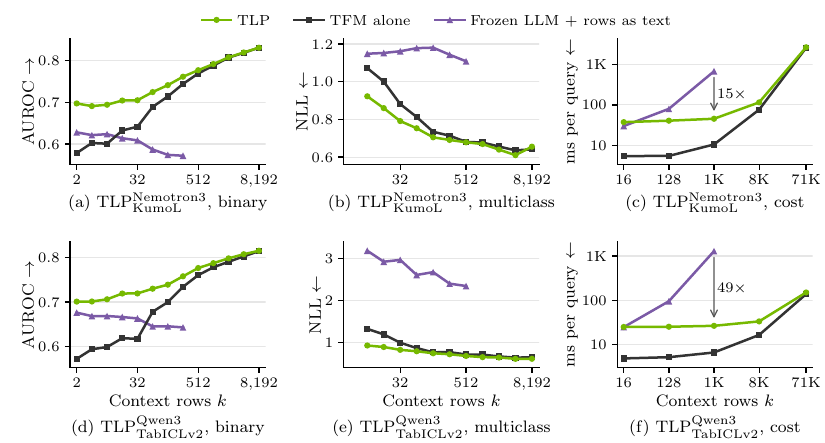}
\caption{\textbf{\tlp{} combines context text with labeled
rows and outperforms both of its components.} Rows show \tlpkumo{}
(Kumo Tabular large with Nemotron 3 Nano 4B) and \tlptabicl{} (TabICLv2 with
Qwen3 4B), each beside its TFM, which observes only the rows, and its frozen
LLM, which receives text and rows as text. \textbf{(a, b, d, e)} Mean AUROC and Negative Log Likelihood (NLL) on
22 binary and 9 multiclass tables. With just two in-context examples (two rows of context), \tlp{} raises mean AUROC over its TFM by up to 22\%. To reach the same accuracy TFM needs 64 to 256 in-context examples.
The frozen LLM trails \tlp{} at every context size, and its line ends prematurly at the
largest context that fits its window on every table. \textbf{(c, f)} Time per query
on \texttt{Diabetes130US}, the TabArena
table with the most context cells, at 32 columns, where \tlp{} is up to 49$\times$ faster than
the frozen LLM at 1,024 rows, its largest context on this table.
Overall, \tlp{} model is the strongest model for every context size and scales well with the context size.
}
\label{fig:overview}
\end{figure}
Tabular data is widely used for predictive modeling. Models learn from transaction histories to detect fraud, purchase records to recommend products, and clinical measurements to support diagnosis~\cite{shwartzziv2022tabular, borisov2024deep, vanbreugel2024position}. Accurate prediction often requires reasoning about what the table records, what its columns mean, and how the observed values relate to the prediction task. Much of this domain information is available as text in table, column, and task descriptions, as well as in guidance from domain experts. In fraud detection, for example, a table description may specify that each row represents an authorization attempt, a column description may clarify that the location refers to the merchant, and a task description may define the target as a confirmed case of unauthorized card use. An analyst’s guidance may further explain why a sequence of small purchases can signal card testing. Together, these descriptions and expert insights explain the patterns in past examples.

An LLM or a Decision Model could, in principle, use textual domain knowledge for prediction by reading it alongside a serialized table~\cite{slack2023tablet, grushina2026you, zhang2026typeddecisionmodelstabular}. The challenge is to learn reliable statistical patterns from labeled rows while also reasoning about their meaning. Language-generation pretraining provides limited preparation for inferring these patterns from in-context examples~\cite{gorla2026illusion, huertas2024gradient, grushina2026you, slack2023tablet, zhang2026typeddecisionmodelstabular}. Serialization also consumes context tokens for every cell, limiting the number of labeled examples available to the model and reducing predictive accuracy~\cite{hegselmann2023tabllm, gardner2024tabula}. 
Tree-based models and Tabular Foundation Models (TFMs) can learn statistical patterns from thousands of labeled rows, but their inputs typically omit the table and task descriptions, column definitions, and expert guidance that give those patterns meaning~\cite{grinsztajn2026tabpfn, ke2017lightgbm, nvidia2026kumotabular}. To our knowledge, no existing foundation model jointly learns from thousands of labeled rows and reasons over the accompanying textual domain knowledge.

An ideal predictive foundation model would combine a TFM’s ability to learn from thousands of labeled rows with an LLM’s ability to reason over textual domain knowledge. Existing approaches pursue this goal from two directions. Text-aware TFMs embed column names and text-valued cells alongside numerical features~\cite{spinaci2025contexttab, schindler2026case, lefebvre2026tile}, but adding descriptions of the table or prediction task has yet to yield consistent gains in predictive accuracy~\cite{spinaci2025contexttab, arazi2025tabstar, lefebvre2026tile}. LLMs adapted to tables can condition predictions on such descriptions, but each serialized row consumes part of the model’s context window~\cite{gardner2024tabula, hegselmann2023tabllm, huertas2024gradient, gorla2026illusion}. For example, TabuLa-8B’s 8,192-token window accommodates at most a few dozen labeled rows on most tables~\cite{gardner2024tabula}. The open challenge is to let textual domain knowledge guide how a model interprets patterns in thousands of labeled rows.

Here we introduce the Tabular-Language Predictor (\tlp{})\footnote{Code is available at \url{https://github.com/NVIDIA/structured-data-models}.}, a multimodal LLM that predicts the label of a query row using both tens of thousands of labeled context rows and accompanying textual domain knowledge. First, a tabular in-context encoder initialized from a pretrained TFM encodes the query row in the context of the labeled examples. Trainable projectors then map the resulting embeddings into the LLM’s input space. Finally, the LLM predicts the query label by conditioning on both the projected embeddings and text describing the domain, the task, or relevant expert insights. We train \tlp{} end to end using a synthetic alignment procedure that pairs synthetic tables with text about the schema, domain, prediction task, and individual queries. This training teaches \tlp{} to combine statistical patterns in the labeled rows with task-relevant information in the text to make accurate predictions across diverse tabular datasets.

We demonstrate the versatility of our approach by applying it to multiple LLM and TFM backbones.
We combine Kumo Tabular~\cite{nvidia2026kumotabular} with Nemotron 3 Nano 4B~\cite{nvidia2025nvidianemotron3efficient} and TabICLv2~\cite{qu2026tabiclv2} with Qwen3 4B~\cite{yang2025qwen3}.
We evaluate the prediction quality of these models at different context sizes across 31 classification tasks
from TabArena, BeyondArena and STRABLE~\cite{erickson2025tabarena,purucker2026beyond,blayer2026strable}. The \tlp{} consistently provides more accurate
predictions than either of its components. In particular, \tlp{} models outperform both the TFM and the LLM at small context sizes and match the TFM at large contexts, where statistical power of in-context examples overpowers semantic knowledge (Figure~\ref{fig:overview}). In binary classification experiments with lower context sizes (under context 32 rows) \tlp{}
models provide a relative 10-20\% AUROC lift over the stronger of their components, with individual tasks
seeing over 50\% lift. The pattern holds on multiclass tasks, where \tlp{} lowers the mean Negative Log Likelihood (NLL) at low contexts by $0.11$ with Kumo Tabular and $0.285$ with TabICLv2.

Unlike an LLM, \tlp{} scales well to large context sizes, keeping a small overhead over the performance of its TFM component. This makes \tlp{} suitable for practical scenarios, saving the user from having to switch between multiple LLM and TFM models for predictive tasks.
Finally, we demonstrate capabilities that existing TFMs lack. With a language model as
the final predictor, \tlp{} can be trained to predict classes absent from the labeled context, and can condition
each prediction on text that accompanies the query, such as a storm warning to predict power outages across counties in the U.S.A. We believe these
results open up promising future research directions with tabular in-context encoder integration enabling a
new data modality for LLMs.

\section{Related Work}
\label{sec:related-work}

\textbf{LLMs as tabular predictors.} LLMs can predict from tables
serialized as text, drawing on what they know about a domain.
Prompting~\cite{requeima2024llm} relies on knowledge from pretraining, and
LIFT~\cite{dinh2022lift} and TabLLM~\cite{hegselmann2023tabllm} fine-tune
the LLM on one table. UniPredict~\cite{wang2023unipredict},
GTL~\cite{wen2024supervised}, TabuLa-8B~\cite{gardner2024tabula} and
MachineLearningLM~\cite{dong2025machinelearninglm} train it across many
tables, and TABLET~\cite{slack2023tablet} asks it to follow written
instructions. Part of their accuracy comes from memorized benchmark
tables~\cite{bordt2024elephants,gorla2026illusion}. However, an LLM learns less per serialized row than trees and TFMs
do~\cite{grushina2026you,hegselmann2023tabllm,huertas2024gradient}, as MachineLearningLM trails TabICL~\cite{qu2025tabicl} by 5.6 accuracy points at 512 rows. \tlp{} instead maps the labeled rows to a fixed number of LLM input tokens, so they never fill its context window.

\textbf{LLM-assisted tabular predictors.} Another line of work uses an LLM
to help a separate tabular predictor. The LLM constructs features in
CAAFE~\cite{hollmann2023large} and FeatLLM~\cite{han2024large}, selects
them in LLM-Select~\cite{jeong2025llmselect}, elicits priors in
LMPriors~\cite{choi2022lmpriors} and AutoElicit~\cite{capstick2025autoelicit}
and supplies class scores in LLM-Boost~\cite{jayawardhana2025transformers}.
Its knowledge stands in for labels, so the gain fades as rows
accumulate~\cite{han2024large,jayawardhana2025transformers}. Such explicit
outputs also cannot convey a rule that changes the labels, a class absent
from the rows or a note about one query. The closest such coupling, an LLM
that reads the class probabilities of a TFM as text, trails \tlp{} in our
ablations (Section~\ref{sec:ablation}).

\textbf{Tabular foundation models.} TFMs learn to predict from the labeled
rows of a table in one forward pass.
TabPFN~\cite{hollmann2023tabpfn} pretrains a transformer on synthetic
tables drawn from structural causal models, and its later
versions~\cite{hollmann2025accurate,grinsztajn2025tabpfn,grinsztajn2026tabpfn},
TabICLv2~\cite{qu2026tabiclv2} and Kumo
Tabular~\cite{qu2026nvidiakumotabularpushing} scale this recipe to larger
tables. TabDPT~\cite{ma2025tabdpt} and Real-TabPFN~\cite{garg2025realtabpfn}
learn from real tables, and TabPFN-3-Plus and Kumo Tabular also
embed text cells. However, none of these models reads the text about a table, such as its column meanings or domain
knowledge.%

\textbf{Text-aware TFMs.} A related line of work embeds the column names
and text cells of a table for a TFM. CARTE~\cite{kim2024carte} and
TARTE~\cite{kim2025table} pretrain on knowledge bases, while
IngesTables~\cite{yak2023ingestables}, TabSTAR~\cite{arazi2025tabstar} and
ConTextTab~\cite{spinaci2025contexttab} embed names and cells with text
encoders. TabPFN Text Adapter~\cite{tajjar2026towards},
CASE~\cite{schindler2026case} and TILE~\cite{lefebvre2026tile} pass such
embeddings to a TFM, and this modular design leads the STRABLE
benchmark~\cite{blayer2026strable}. Text about the task, however, has not
helped them. LLM-written column descriptions gave ConTextTab no
significant gain, and a dataset description gave TabSTAR no measurable
advantage in its design experiments.%

\textbf{Multimodal encoders for LLMs.} Multimodal models connect an encoder
of another data type to an LLM through trainable projections, as
LLaVA~\cite{liu2023visual}, BLIP-2~\cite{li2023blip} and
Flamingo~\cite{alayrac2022flamingo} do for images. The alignment data
decides what such a model can do, as LLaVA without its instruction
data falls from 85.1\% to 21.5\% of the score of a text-only GPT-4.
Time-LLM~\cite{jin2024timellm}, GraphToken~\cite{perozzi2024let} and
HeLM~\cite{belyaeva2023multimodal} extend this design to time series, graphs
and health records. HeLM predicts disease risk but learns each task in its
weights, not from labeled rows. TableGPT2~\cite{su2024tablegpt2} and
TAMO~\cite{li2025tamo} project table representations into an LLM for
question answering, not prediction. Closest to our setting,
\citet{azevedo2026relational} pass frozen Relational
Transformer~\cite{ranjan2026relational,ranjan2026rtj} embeddings to an LLM,
but the LLM relies on its prompt text and outperforms the encoder on only 2
of 10 tasks. \tlp{} shows that a multimodal LLM of this kind can outperform its encoder, a TFM, when the two are trained together on synthetic tables whose labels depend on both the rows and the text.

\begin{figure}[!t]
\normalcolor
\centering
\includegraphics[width=\linewidth]{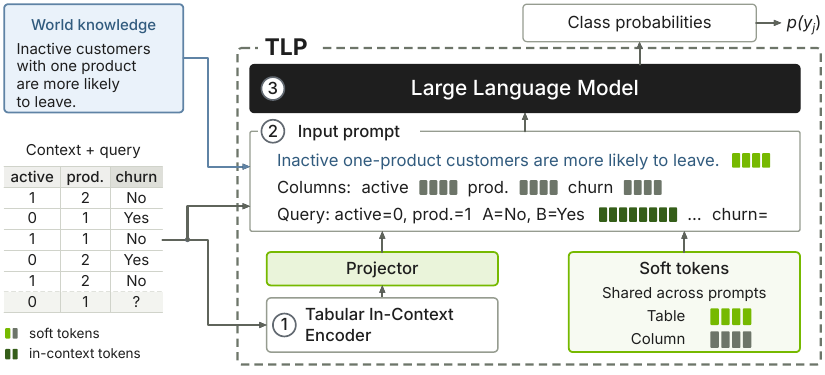}
\caption{\textbf{\tlp{} lets an LLM learn from labeled rows
through a Tabular In-Context Encoder.} \textbf{(1)} The encoder reads the
query row with the labeled in-context examples, and a trainable projector
maps its output to a few LLM input tokens. \textbf{(2)} The prompt places
these tokens beside the context text and soft tokens shared across prompts, and maps each class to an answer letter, here \texttt{A} for
\texttt{No} and \texttt{B} for \texttt{Yes}. \textbf{(3)} A softmax over
the logits of the answer letters gives the class probabilities. The
projector, the soft tokens and LoRA adapters on both models are trained
jointly. The rows are illustrative and the text is abbreviated.}
\label{fig:architecture}
\end{figure}
\titlespacing*{\section}{0pc}{2ex plus4pt minus3pt}{5pt}\section{Model Architecture}\titlespacing*{\section}{0pc}{3ex plus4pt minus3pt}{5pt}
\label{sec:model-architecture}

\noindent\tlp{} predicts the label of a query row $\vx_j^\star$ by
conditioning jointly on $k$ labeled in-context examples
$\gD_t=\{(\vx_i,y_i)\}_{i=1}^{k}$, the schema $S$ with its column and
class names, and the context text $W$ (Figure~\ref{fig:architecture}). An
LLM learns less than a TFM from labeled rows serialized into its prompt,
and the serialized rows quickly exceed its context window. \tlp{}
therefore leverages a Tabular In-Context Encoder to map the labeled rows
to a few LLM input tokens and serializes only the schema and the context
text into the prompt. The encoder thus represents the statistics of the
labeled rows, and the LLM interprets the meaning of the text.

\textbf{Tabular In-Context Encoder.} To represent these statistics, the
encoder maps any number of labeled rows to a fixed number of tokens
(step 1). We initialize it from a pretrained TFM,
TabICLv2~\cite{qu2026tabiclv2} or Kumo
Tabular~\cite{qu2026nvidiakumotabularpushing}, and retain every layer
before its classification head. The input of this head encodes the query
row conditioned on the in-context examples, and depends only on its
query and the context because queries do not attend to one another. As
in other TFMs, the encoder processes the query and context under $V$
input views that permute the features and vary their preprocessing
(Appendix~\ref{app:arch-details}). Diverging from the typical TFM config,
every view uses the same class order as the LLM prompt, so the encoder 
and the LLM refer to the same classes. A
trainable projector maps the representation $\vh_j^{(v)}$ of view $v$ to
one LLM input token,
\begin{equation}
 \mathbf b_j^{(v)}=g\bigl(\vh_j^{(v)}\bigr)+\ve_v,
 \qquad v=1,\ldots,V,
 \label{eq:in-context-tokens}
\end{equation}
where $g$ is a multilayer perceptron shared across views and $\ve_v$ is a
learned view embedding. Only the encoder's cost grows with $k$,
since the LLM receives the labeled rows as $V$ in-context tokens, at most
eight at evaluation.

\textbf{Prompt.} The prompt conveys what these tokens cannot, namely what
the table, its columns and its classes mean (step 2). It opens with the
table description and four learned table tokens~\cite{lester2021power}.
The number of context rows follows, and each column appears with its
name, type and description and the same four learned column tokens
(Appendix~\ref{app:architecture}).
Any text about the query then precedes the query feature values.
Categorical and string values appear as text, and each numeric value also
carries its percentile among the context values of its column.
The mapping from classes to answer letters reports the
class frequencies of the labeled context. The in-context tokens follow
it, with an instruction to apply any change to the labeling rule that
the text states. The prompt
thus integrates the statistics of the labeled rows into the text that
explains the table.

\textbf{Prediction.} From this prompt, the LLM predicts at a single
answer position without generating a rationale (step 3). A softmax over
the logits of single-token answer letters $a_y$, one per class $y$,
yields the class probabilities. \tlp{} thus returns a probability for
every class, so its predictions are scored like those of a TFM.

\section{Synthetic Alignment Training}
\label{sec:tlp-pretraining}

\begin{figure}[!t]
\normalcolor
\centering
\includegraphics[width=\linewidth]{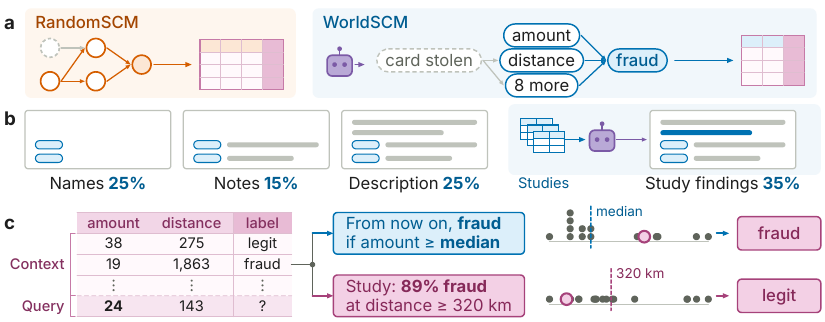}
\caption{\textbf{The synthetic training corpus.}
\textbf{(a)} \textbf{Drawing tables.} Tables are drawn from causal graphs, sampled%
for each
RandomSCM table (dashed nodes have no column) and written once per
WorldSCM schema by an LLM agent (purple). Shaded nodes mark the target.
\textbf{(b)} \textbf{Varying the context text.} The four levels of context text and their shares, with
study findings written by an LLM agent from separate studies of the
schema.
\textbf{(c)} \textbf{Changing the labels through text.} Without text, the query is \texttt{legit}. A notice
relabels it \texttt{fraud} because its amount (ringed) reaches the
median of the in-context amounts. A paired table relabels every row by
a cutoff on distance, which only its study report conveys.}
\label{fig:stage2-recipe}
\end{figure}

\tlp{} must learn when to rely on the in-context examples and when to
rely on the text. 
These usually fall into one of the following scenarios:
(1) The table examples are insufficient and the model needs to rely on
external context to make the prediction.
(2) The table examples are sufficient or more signal-rich than the
additional context.
(3) The table examples are signal-rich, but the context conveys information
not present in the data, such as a rule or a policy change.
We train \tlp{} for all three
situations with one prediction objective.

Real tables do not record which situation a task presents, so we
train on synthetic tables that set it by construction. As in TFM
training, they are drawn from structural causal models
(SCMs)~\cite{qu2026tabiclv2, hollmann2023tabpfn,nvidia2026kumotabular}.
Each table comes with context text that describes it, reports study
findings or states a labeling rule
(Figure~\ref{fig:stage2-recipe}).

\subsection{Synthetic Task Families}
\label{sec:synthetic-tasks}
A training task pairs a table with a query row and is formally the tuple
\begin{equation}
 e=\bigl(\gD_t,\ \vx_j^\star,\ y_j,\ S,\ W\bigr),
 \label{eq:training-task}
\end{equation}
where $y_j$ is the label of the query row and the other symbols follow
Section~\ref{sec:model-architecture}. Tasks whose tables share a generating process form a task family.
We build two such families with PluRel~\cite{kothapalli2026plurel},
RandomSCM and WorldSCM. In both, rows drawn from an SCM are split into in-context examples and query rows. The context size $k$ ranges from
2 to 8,192, and whole RandomSCM tables and WorldSCM schemas are held
out for validation (Appendix~\ref{app:corpus-preparation}). The two
families thus differ in whether the text of a table carries meaning.

\textbf{RandomSCM.}
RandomSCM tables carry no semantic meaning and therefore train \tlp{} to predict
from the in-context examples alone. Each table has its own SCM, whose
directed acyclic graph of 3 to 16 nodes comes from one of ten
random-graph generator settings. Every edge of this graph applies a
function from one of eight families, such as linear maps, small neural
networks and tree ensembles. Noise is added at every node. Columns observe a random subset of these nodes, one categorical node is denoted the target, and the rest stay
hidden (Figure~\ref{fig:stage2-recipe}a).%
Table rows are then generated by sampling the values of the root
nodes and passing values to the leaves, following the SCM definition.
Since the columns and categories carry no semantically meaningful names,%
the labeled rows are the only source of information
about the task.%

\textbf{WorldSCM.}
By contrast, WorldSCM tables carry semantic meaning and train \tlp{} to
combine the in-context examples with descriptions. 
To achieve that, we generate 5,790 schemas with LLM agents, modeling
organizational records, such as card payments.
A schema states what a row represents and what each feature
and class means, and it fixes an SCM over these variables. For each
table, we sample the SCM parameters and draw rows, which in
15\% of tables repeat the same entities%
(Appendices~\ref{app:worldscm-authoring} and~\ref{app:worldscm-design}).
Tables of one schema thus share their graph and variable meanings but
differ in effect sizes, noise levels and class frequencies.

\subsection{Language-Based Supervision}
\label{sec:training-text}

\textbf{Context text.}
Context text conveys what a table means and can add facts about
its population. Each WorldSCM table comes with one of four levels of
this text (Figure~\ref{fig:stage2-recipe}b). The first level gives the
column names alone, the second adds a note for each column, and the
third adds the schema description. The fourth level replaces the
notes and description with study findings, which an LLM agent writes
from statistics pooled over four separate realizations of the schema.
Computed from many rows, these findings report what a few
in-context examples cannot, such as the frequency of each class and the
columns that separate the classes.

\textbf{Query-time labeling rules.}
A notice trains \tlp{} to follow a labeling rule that changed after the
in-context examples were labeled. Figure~\ref{fig:stage2-recipe}c shows
such a notice for card payments, under which a payment is fraud
whenever its amount reaches the median of past payments. The
in-context examples keep their old labels, while the query label
follows the notice. Other notices swap two classes or state
policies that remap classes within bands, categories or conditions. In every case, only the text reveals the new rule.

\textbf{Paired-table supervision.}
Paired tables train \tlp{} to infer a feature's relation to the
target from the text. A paired table is a copy of a WorldSCM table with
the same feature values and the same split into in-context and query
rows. We pair up to a quarter of the WorldSCM tables in this way.
Whereas a notice changes only the query label, the paired table
relabels every row by a cutoff rule on one numerical feature. Each row
breaks this rule with probability 0, 0.1 or~0.2. The context text of the
paired table never states the rule. It reports the class counts of an
independent study on each side of the cutoff instead
(Figure~\ref{fig:stage2-recipe}c). With few in-context examples, only
this report reveals which feature sets the labels. A tenth of the
studies are too small, mismatched or irrelevant, so that \tlp{} learns
to discount them.

\subsection{Training Objective and Optimization}

Let $P_e(\phi)$ be the LLM prompt of a training task $e$
(Eq.~\ref{eq:training-task}), which depends on the trainable parameters
$\phi$ of \tlp{} through its soft tokens and in-context tokens. 
The target completion is
$c_e=(a_{y_j},\tau_{\mathrm{end}})$, where $a_{y_j}$ is the answer
letter of the correct class and $\tau_{\mathrm{end}}$ is the
end-of-turn token. For a batch $\mathcal B$ of queries, we minimize
\begin{equation}
 \mathcal L(\phi)
 = -\frac{1}{|\mathcal B|}\sum_{e\in\mathcal B}\frac{1}{2}
   \sum_{u=1}^{2}
   \log p_\phi^{\mathrm{vocab}}
   \bigl(c_{e,u}\mid P_e(\phi),c_{e,<u}\bigr),
 \label{eq:tlp-sft}
\end{equation}
where $c_{e,<u}$ denotes the preceding completion tokens and
$p_\phi^{\mathrm{vocab}}$ is the full LLM vocabulary next-token
distribution. 
The loss is computed only at completion positions and
weights every query equally.%

The projector and the soft tokens are trained in full, whereas the
in-context encoder and the LLM are tuned through low-rank adapters
(LoRA)~\cite{hu2022lora} for 10,000 steps
(Table~\ref{tab:stage2-settings}). LoRA is applied to the attention and
feed-forward matrices of both models and, in Nemotron, to the Mamba
input projections (Appendix~\ref{app:architecture}). Since every task shares
this objective, the corpus alone decides when \tlp{} relies on the
rows and when on the text.

\section{Experiments}
\label{sec:experiments}
\label{sec:experiment-design}

We evaluate how well \tlp{} combines labeled rows with text.
Section~\ref{sec:context-sizes} compares its prediction error with that
of its two components across context sizes, and
Section~\ref{sec:ablations-all} isolates the contributions of the
architecture, the training data and the context text. To demonstrate%
that the
results hold across backbones, we train two \tlp{}
models. \tlpkumo{} pairs the Kumo Tabular large
encoder~\cite{qu2026nvidiakumotabularpushing} with Nemotron 3 Nano
4B~\cite{nvidia2025nvidianemotron3efficient}, and \tlptabicl{} pairs
TabICLv2~\cite{qu2026tabiclv2} with Qwen3-4B-Instruct-2507~\cite{yang2025qwen3}.
Qwen3 4B refers to this instruction-tuned variant throughout.
Both are trained with the recipe of Section~\ref{sec:tlp-pretraining}.

\begingroup
\normalcolor
\subsection{Datasets and Evaluation Protocol}
\label{sec:protocol}

Our evaluation asks how prediction error changes with the number of
labeled rows, so it needs tables large enough to supply up to 8,192
in-context examples. We therefore take every classification table in TabArena, BeyondArena and STRABLE~\cite{erickson2025tabarena,purucker2026beyond,blayer2026strable} that has a context pool of more than 8,192 rows and at most eight classes and 100 feature columns. This yields 31 tables, 22 binary and 9 multiclass (Appendix~\ref{app:datasets}). Each table receives one fixed split, stratified, grouped or temporal as its
data require, so the splits differ from the official protocols of the
source benchmarks. Context sizes are powers of two,
from 2 rows on binary tables and from the class count, rounded up to a power of two, on multiclass tables up to 8,192. At each size, we draw the in-context examples with three seeds
and give every method the same contexts.
We score binary tables by AUROC
and multiclass tables by negative log-likelihood (NLL), averaged over the seeds~\cite{purucker2026beyond}.

\textbf{Obtaining the \tlp{} textual prompt.}%
Each task comes with one context text. This text holds a table description, a note for each feature, and the description of possible answers. Every method that can consume text receives it unchanged across context sizes and seeds. We wrote the table, feature, and task descriptions using an LLM agent from the documents that the suite's
metadata points to, such as the provider's documentation, its papers and the domain literature. To keep the test rows out of the prompt, the
texts state class-conditional findings from the table's own
records only qualitatively and do not draw on community analysis of the dataset to prevent data leakage. 
Figure~\ref{fig:prompt-short} shows how a prompt combines this text with the soft tokens and encoded table context.
Everything before the ``Query row'' is shared by all queries of a task and
can be cached, so only the values in this row change between predictions

\begin{figure}[!t]
\normalcolor
\definecolor{pfTemplate}{HTML}{8C8C8C}
\definecolor{pfTable}{HTML}{8F6A1D}
\definecolor{pfColumns}{HTML}{4A7B39}
\definecolor{pfQuery}{HTML}{44808D}
\definecolor{pfClasses}{HTML}{634096}
\definecolor{pfVerdict}{HTML}{536480}
\definecolor{pfVerdictBox}{HTML}{616161}
\definecolor{pfInstruction}{HTML}{262626}
\definecolor{pfChip}{HTML}{6D9224}
\newcommand{\pfchip}[2]{{\setlength{\fboxsep}{1.2pt}\colorbox{#1}{\textcolor{white}{\normalfont\ttfamily\bfseries #2}}}}
\newcommand{\pfkey}[3]{\raisebox{-0.15ex}{\textcolor{#1}{\rule{0.75em}{0.75em}}} & {\sffamily\bfseries\small #2}\\[-1pt]
 & {\sffamily\footnotesize #3}\\[1pt]}
\noindent\parbox[c]{0.76\linewidth}{
\fbox{\parbox{0.955\linewidth}{\footnotesize\ttfamily\frenchspacing\raggedright
\input{tables/prompt_short.tex}}}
}\hfill
\parbox[c]{0.225\linewidth}{
\begin{tabular}{@{}p{0.8em}@{\hspace{0.5em}}>{\raggedright\arraybackslash}p{0.92\linewidth}@{}}
\input{tables/prompt_short_legend.tex}
\end{tabular}}
\par\medskip
\caption{\textbf{The anatomy of a \tlp{} prompt.} The first test query of the STRABLE table food-event at 32 context rows, with [...] marking omitted text.
\pfchip{pfChip}{T} marks the four table tokens, each \pfchip{pfChip}{C} the
four tokens of the column before it, and \pfchip{pfVerdictBox}{V} the in-context encoder's embeddings. Appendix~\ref{app:prompt-layout} shows the complete prompt.}
\label{fig:prompt-short}
\end{figure}

\endgroup

\begingroup
\normalcolor
\subsection{Prediction across Context Sizes}
\label{sec:context-sizes}

\begin{figure}[t]
\normalcolor
\centering
\includegraphics[width=\linewidth]{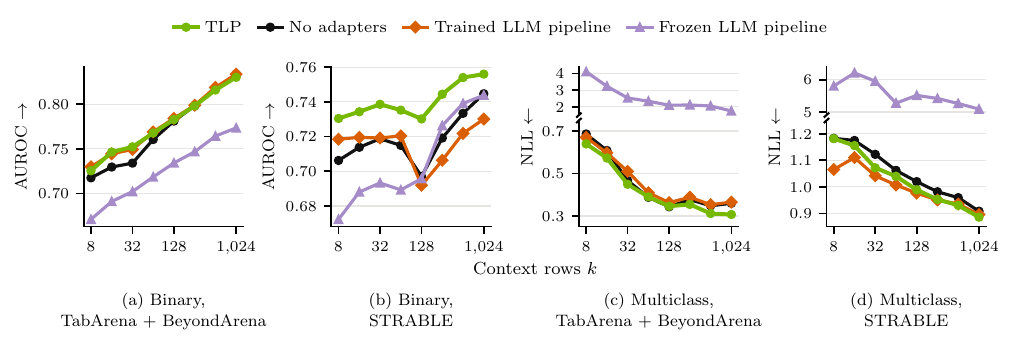}
\caption{\textbf{Architecture ablations of \tlptabicl{}.} 
Lines show \tlp{} and its three simplified variants. Panels
show mean AUROC on binary tables \textbf{(a, b)} and mean NLL on multiclass tables
\textbf{(c, d)}, on TabArena and BeyondArena \textbf{(a, c)} and on STRABLE \textbf{(b, d)}.
Simplified variants come close to \tlp{} on some table groups, but none
matches it on all four.
Appendix~\ref{app:ablation-kumo} shows the same ablation for \tlpkumo{}.
}
\label{fig:ablation}
\end{figure}

\textbf{The largest gains over the TFM occur at small context sizes.}
With few labeled rows, \tlp{} improves most over its TFM component
(Figure~\ref{fig:overview}). At a context size of 2, \tlpkumo{} raises mean binary AUROC over Kumo Tabular by 19\%, while \tlptabicl{} raises it over TabICLv2 by 22\%. Multiclass tasks follow the same pattern, since at a context size of 8 the two models lower mean NLL relative to their TFMs
by 0.109 (10.1\% relative) and 0.398 (30.2\% relative), respectively.
\tlp{} thus gains most where labeled rows are fewest.

\textbf{As the context grows, \tlp{} converges to its TFM.}
With more rows, the statistical evidence outweighs the context text and the advantage of \tlp{} narrows, yet its error does not degrade materially relative to its TFM. \tlptabicl{} never trails TabICLv2 on average at any measured context size, though its gain at large sizes is slim.%
In this average, the context text thus adds little with many rows.

\textbf{On text-rich tables, the lead of \tlp{} persists.}
Across the 57 tables of Section~\ref{sec:ablations-all}, context text
helps only while it conveys what the rows do not. On the numeric binary tables of TabArena and BeyondArena, 256 rows appear to
show what the text states, as both models then match their TFMs within 0.004 AUROC. The rows alone cannot convey what the string columns of STRABLE tables
mean, since they mostly name drugs, devices and foods. There, \tlptabicl{} leads TabICLv2 by 0.044 AUROC
at 1,024 rows, and both models lower NLL. Only \tlpkumo{} trails its TFM, by 0.008 binary AUROC. With many rows, \tlp{} keeps its lead on most tables with meaningful features and elsewhere matches its encoder.

\textbf{The frozen LLM trails \tlp{} and reaches its context limit.}
Both \tlp{} models also outperform their other component, the frozen LLM, which reads the in-context rows as text, on both task types. On binary tasks with few rows, the LLM scores higher
than the TFM, up to a context size of 8 for Kumo Tabular and 32 for
TabICLv2. \tlp{} nevertheless exceeds both components in this range, so
it combines their evidence rather than inheriting the better of the
two. On multiclass tasks, the LLM trails the TFM at every size. From 512 rows on binary tables and 1,024 rows on multiclass tables, some of its prompts exceed the context window. Up to
this limit, the LLM remains worse than \tlp{} in every case, and more rows do not close the gap.

\endgroup

\subsection{Ablations with Model Architecture, Data Recipes and Context Semantics}
\label{sec:ablations-all}

We ablate the three components of \tlp{} in turn, namely its
architecture, its training corpus and its context text. Every ablation
changes one component and keeps the rest of the recipe. The ablations
cover context sizes from 8 to 1,024 rows rather than up to 8,192,
because they test what each component contributes rather than how
\tlp{} scales. This smaller range admits 57 tables instead of 31 (25 from
TabArena, 10 from BeyondArena and 22 from STRABLE), which supports each conclusion with 26 more tables.

\begingroup
\subsubsection{Model Architecture}
\label{sec:ablation}

\endgroup

The architecture ablation asks which parts of \tlp{} its gains require,
using \tlptabicl{}, which applies LoRA of rank 8 to the LLM and rank 16 to TabICLv2. We compare it with three simplified alternatives. The first, \emph{No adapters}, removes LoRA from both backbones but trains the
projector and the soft tokens as before. The other two are pipelines
that replace the in-context encoder with the class probabilities of a
frozen TFM, given to the LLM as text such as ``A 78.3\%, B 21.7\%''.
The \emph{Trained LLM + Frozen TFM pipeline} applies LoRA of rank 8 to the LLM,
whereas the \emph{Frozen LLM + Frozen TFM pipeline} reads the same text without training. We call them the trained and frozen LLM pipelines. Trained variants share the \tlp{} corpus and setup, and all receive the same context text
(Figure~\ref{fig:ablation}).

\textbf{End-to-end training is necessary.}
The frozen LLM pipeline trails every trained variant by a wide margin
(Figure~\ref{fig:ablation}), so without alignment training the LLM makes
poor use of the TFM predictions. Among the trained variants, \tlp{}
performs best, showing the benefit of applying LoRA to both the LLM 
and the in-context
encoder. Training only the projector and the soft tokens, as in the No
adapters variant, still comes within 0.01 to 0.02 AUROC of \tlp{} on
TabArena and BeyondArena. The trained LLM pipeline comes within 0.01 AUROC, so such
simplified variants may suit settings in which LoRA training of the LLM
is not an option.

\begin{wrapfigure}{r}{0.33\linewidth}
\vspace{-16pt}
\normalcolor
\centering
\includegraphics[width=\linewidth]{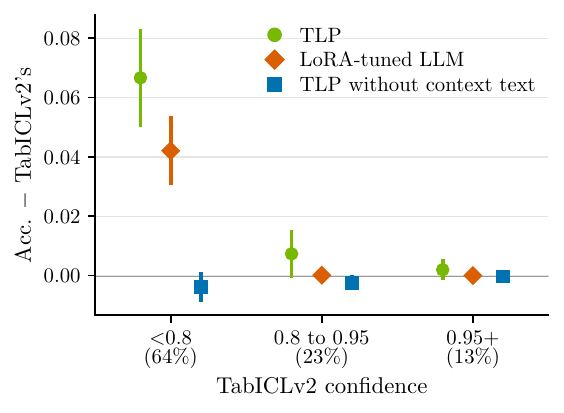}
\vspace{-26pt}
\caption{\textbf{Overrides of uncertain TabICLv2 verdicts raise
accuracy on STRABLE.} Accuracy gain over TabICLv2 at 128 to 1,024 rows,
by top-class probability.}
\label{fig:why}
\vspace{-14pt}
\end{wrapfigure}
\textbf{With 128 to 1,024 rows, \tlp{} overrides an uncertain TabICLv2
more often than the trained pipeline.}
\label{sec:why}
The trained LLM pipeline reads only the class probabilities
of TabICLv2. It therefore cannot tell whether an uncertain prediction
stems from too few context rows (epistemic uncertainty) or from noise
inherent to the task (aleatoric uncertainty). \tlp{} can receive it through the
projected embedding provided by the tabular in-context encoder. We count an override wherever the predicted class differs from that of TabICLv2. We use
128 to 1,024 context rows, where epistemic uncertainty is lower
(Figure~\ref{fig:why}). On STRABLE, \tlp{} overrides more of the rows on
which the top-class probability of TabICLv2 is below 0.8 than the
pipeline does, and these overrides raise its accuracy further above
TabICLv2. Without the context text, \tlp{} overrides fewer of these rows
than the pipeline and gains nothing over TabICLv2, so the beneficial overrides need the context text. On these rows, \tlp{} is more accurate than the pipeline on 13 of 22 STRABLE tables but only 11 of 35 TabArena and BeyondArena tables
where text and semantically-rich data is scarcer.

\subsubsection{Training Data Recipe}
\label{sec:ablation-data}

\begin{figure}[t]
\centering
\includegraphics[width=\linewidth]{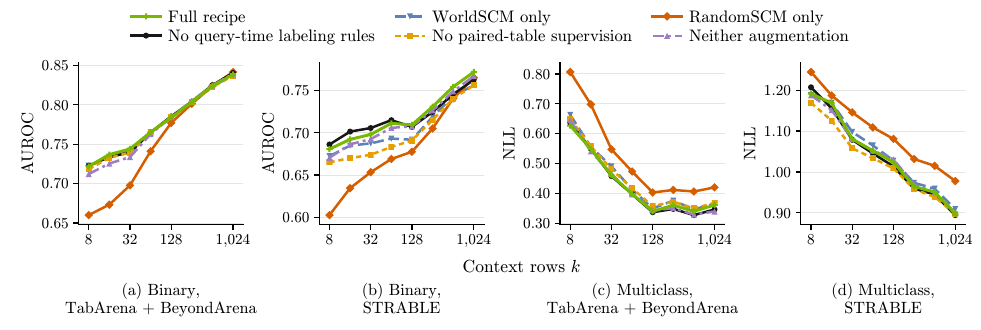}
\caption{\textbf{Training data recipe ablation.} \textbf{(a, b)} Mean
AUROC on 29 binary tables from TabArena and BeyondArena and 9 from
STRABLE. \textbf{(c, d)} Mean NLL on 6 and 13 multiclass tables from the same
groups.%
}
\label{fig:data-ablation-task}
\vspace{-10pt}%
\end{figure}

The data ablation asks which parts of the synthetic corpus of
Section~\ref{sec:tlp-pretraining} the gains of \tlp{} require. We
compare the full recipe with five variants. Two use a single task
family, either WorldSCM or RandomSCM. The other three use both
families but remove the query-time labeling rules, the paired-table
supervision or both. All six models pair the Kumo Tabular large encoder
with Nemotron 3 Nano 4B, start from the same initialization and train
for 3,000 optimizer steps rather than the 10,000 of the main models. Each corpus holds the same number of training
tables and supervised queries, with the same distribution of queries per
table. We evaluate every variant on the 57 ablation tables with the
protocol of Section~\ref{sec:experiments} and the same context text
(Figure~\ref{fig:data-ablation-task}).

\textbf{WorldSCM tables carry the gain.}
RandomSCM tables alone train the weakest model on every table group, most at small sizes
(Figure~\ref{fig:data-ablation-task}). These tables carry no meaning,
so they cannot train \tlp{} to use the context text. Added to WorldSCM
tables, they still help on STRABLE binary tables, where the
WorldSCM-only model trails the full recipe at most sizes. They thus appear to prevent overreliance on the LLM.

\textbf{Paired tables help most on STRABLE binary tables.}
Both variants without paired tables trail the full recipe in AUROC on STRABLE binary tables at small and medium context sizes (Figure~\ref{fig:data-ablation-task}b). STRABLE tables carry the most text, which Section~\ref{sec:ablation} showed to raise the influence of the LLM. On STRABLE multiclass tables, however, removing paired tables lowers NLL slightly. Removing only the query-time labeling rules changes the curves little, as the benchmark tables contain no notices.

\begingroup
\normalcolor
\subsubsection{Context Semantics}
\label{sec:semantics}

\begin{figure}[t]
\normalcolor
\centering
\includegraphics[width=\linewidth]{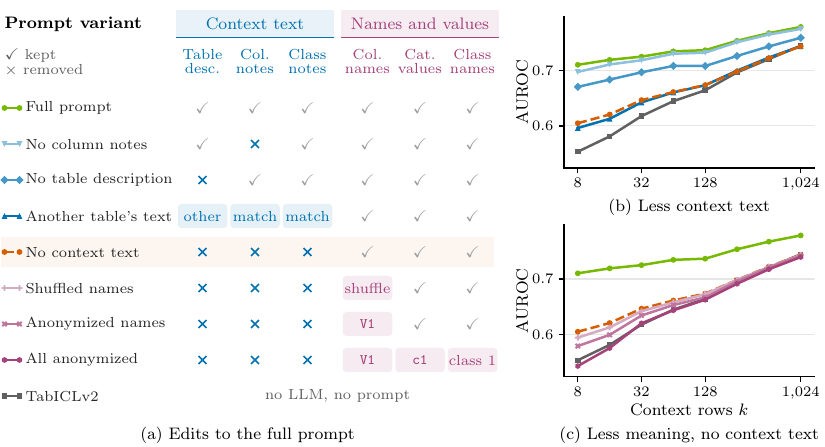}
\caption{\textbf{The gain of \tlptabicl{} over its encoder comes from
the context text.} \textbf{(a)} Each variant's edits to the full prompt. 
\textbf{(b, c)} Mean AUROC (one-vs-rest on multiclass tables) on
the 25 STRABLE tables with every variant at 8 to 1,024 rows, as context
text \textbf{(b)} or meaning \textbf{(c)} is removed.}
\label{fig:prompt-ablation}
\vspace{-16pt}%
\end{figure}

This ablation asks whether \tlp{} gain comes from its prompt or from training. We edit the prompt of \tlptabicl{} at test time, removing or replacing the context
text and anonymizing names and values
(Figure~\ref{fig:prompt-ablation}a). Every variant runs the same checkpoint, so changes in AUROC come from the prompt.

\textbf{The context text carries the gain over the encoder.}
The lead of \tlp{} over TabICLv2 is largest where rows are few and mostly disappears without the context text
(Figure~\ref{fig:prompt-ablation}b). At 8 rows the full prompt leads by
0.157 AUROC, whereas the prompt without text keeps only a third of this
lead, which the table's names and values still support. Removing the table description costs 0.045 AUROC at 8 rows, more than four times the cost of removing the column notes. Knowing what the table records
thus appears to matter more than details about each column. As rows
accumulate, the encoder's statistical evidence takes over and
every cost shrinks.

\textbf{Without matching meaning, \tlp{} falls back to its encoder.}
\tlp{} appears to disregard text that does not fit the table. Another table's text performs like no text, within 0.009 AUROC,
and a paired bootstrap over tables (2,000 resamples) finds no difference at the 95\% level at any size. The column names still convey meaning on their own. Anonymizing them costs a further 0.026 AUROC at 8 rows, whereas shuffling them keeps their vocabulary and shows no significant cost. With all names and values anonymized,
\tlp{} stays within 0.007 AUROC of TabICLv2
(Figure~\ref{fig:prompt-ablation}c). It thus degrades to its encoder
rather than below it.

\endgroup

\section{Case Studies of Novel Capabilities}

\subsection{Prediction on Unseen Classes}
\label{sec:case-unseen}

A tabular in-context learner predicts among the labels of its context
rows, so it cannot predict a class not seen in context, such as a
product category launched after the records were collected or a medical diagnosis
absent from a small sample. \tlp{} takes its candidate classes from the
prompt, which maps every class to an answer letter, so a class described
only by its name and the table text can be chosen. We evaluate \tlp{} on predicting among seen and unseen classes together,
a task known as generalized zero-shot learning (GZSL)~\cite{chao2016empirical,xian2019zero}.

\textbf{Setup.} We select the 25 of the 97 tables from TabArena, BeyondArena
and STRABLE that have at least three classes and support
every context size up to 512 rows. We evaluate each with one class removed from
the context rows, and two removed on the 9 tables with at least 4 classes. A held-out class
keeps its answer letter, and the prompt states its frequency as
``\texttt{none in the context rows}''. To train \tlp{} for this setting, we add copies of WorldSCM tables
whose context lacks one or two classes. We compare \tlp{} with the LLM alone, each trained with and without
these examples. The LLM alone has LoRA adapters with about as many trainable parameters as \tlp{} and reads the text and query row but no context
rows. Prompts are otherwise identical. Following the GZSL literature, we report
the area under the seen-unseen accuracy curve (AUSUC), which sweeps a
penalty $\gamma$ on the scores of the seen classes~\cite{chao2016empirical}. Appendix~\ref{app:gzsl} gives further metrics.

\textbf{Training \tlp{} on unseen examples delivers the best GZSL performance.}
Without unseen examples, \tlp{} rarely answers with a held-out class, so the harmonic mean of its seen- and unseen-class accuracy without a penalty falls to 0.02 by 512 rows. Trained
with them, it has the highest AUSUC and harmonic mean at every size
(Figure~\ref{fig:case-studies}a,b). The LLM alone, trained the same way,
can also choose a held-out class, but its scores stay flat as rows
are added. The AUSUC of \tlp{} rises instead, and its lead grows from 0.02
at 8 rows to 0.11 at 512. This lead comes from the seen classes, whose
NLL falls as \tlp{} learns from the rows (Figure~\ref{fig:case-studies}c).

\textbf{Training with unseen examples does not harm seen-class prediction.}
When every class has context rows, training \tlp{} with unseen examples
raises its NLL by at most 0.005 (Figure~\ref{fig:case-studies}c).

\textbf{Limitations.} \tlp{} learns about a class without context rows only from its
name and the table text, as the LLM alone does. Its accuracy on unseen classes is thus bounded by the zero-shot ability of its LLM, which is weak at 4B parameters. Its unseen-class predictions also vary widely across tables, and further tuning of the synthetic examples could stabilize them (Appendix~\ref{app:gzsl}). We therefore present prediction on unseen classes as a new capability for future work to improve, not yet as a strong generalized zero-shot classifier.

\begingroup
\subsection{Predicting Power Outages from Storm Warnings}
\label{sec:case-storm}
% The case-study figure (Section 8): unseen classes in panels a to c, storm outages in panels d to f.
% a: unseen_example.pdf (TikZ, unseen_example.tex) with unseen_legend.pdf; b, c: unseen_ausuc.pdf, unseen_nll.pdf;
% d to f: storm_panes.pdf, drawn and lettered by misc/paper/build_storm_outages.py. Needs graphicx and adjustbox.
\usetikzlibrary{fit,backgrounds,shapes.geometric}% panel a's libraries, loaded here in vertical mode
\begin{figure}[!t]
\normalcolor
\centering
% panels a to c in one picture (unseen_panel.tex): the Input of panel a on the left, panels b and c on the right
% under their legend, and the model with its options below them, connected to the Input. Natural size.
\input{figures/case_study_panes/unseen_styles}%
\noindent\input{figures/case_study_panes/unseen_panel}\par

\vspace{2pt}% the storm row below panels a to c
\includegraphics[width=\linewidth]{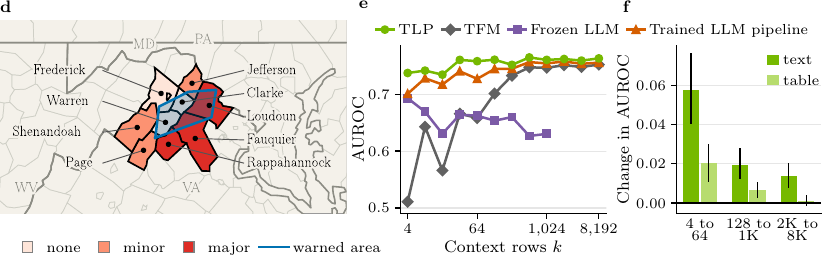}
\caption{\normalcolor\textbf{\tlp{} predicts classes absent from its
context rows, and with each storm warning's text it has the highest
outage AUROC at every context size.} \textbf{(a-c)}, Unseen classes on
25 tables, with one or two classes removed from the context rows.
\textbf{(a)}, An example, in which only the text describes the answer
class. \textbf{(b)}, Area under the seen-unseen accuracy curve (AUSUC),
higher is better. \textbf{(c)}, NLL when every class has context
rows, lower is better. ``+unseen'' adds training tables whose context
rows lack some classes; LLM-only reads the prompt but no context rows.
\textbf{(d-f)}, County power outages within six hours of severe storm
warnings. \textbf{(d)}, One test warning, with counties filled by outcome,
warned ones outlined and the warned area in blue. \textbf{(e)}, Mean macro AUROC
over 960 test rows of 201 events, higher is better;
the frozen LLM's prompts exceed its window from 2,048 rows. \textbf{(f)},
Change in \tlp{}'s AUROC from the event text and from the table's world
knowledge alone, by band of context sizes, with 95\% intervals over
resampled events.}
\label{fig:case-studies}
\end{figure}

Many decisions pair a table of past cases with text written for the
case at hand. When the National Weather Service issues a severe
thunderstorm or tornado warning, a utility must decide where to send
repair crews. The warning says where the storm
is heading but not how many customers each county serves, whereas past
county records say how each county fared but not which counties lie in
the storm path. We build this task from public records to test
whether \tlp{} combines such per-query text with labeled rows.

\textbf{Setup.} Each row is a county at the issuance of a warning or
during a quiet hour without one, with 16 features that describe the
county~\cite{brelsford2026eaglei,censusPopest2024,censusGazetteer2024},
its current and recent outages, its response to past warnings and the
calendar. The label counts the customers newly without power within six
hours as none (under 100), minor (100 to 1,000) or major (over 1,000),
from the Department of Energy's EAGLE-I outage
records~\cite{brelsford2026eaglei}. The 19,948 context rows, from March
2024 to May 2025, carry no text. Each of the 960 test rows, which cover
201 events from June to December 2025, adds the text of its event,
either the warning as issued with county names withheld~\cite{iemWarnings}
or a statement that none is in effect, followed by nearby storm
reports~\cite{spcReports}. Every text-reading method receives this text
and the table's world knowledge. We use 4 to 8,192 context rows with
three seeds and report mean macro AUROC with intervals over resampled
events (Appendix~\ref{app:storm}).

\textbf{Observations.} \tlp{} has the highest AUROC at every context
size (Figure~\ref{fig:case-studies}e), and the event text accounts for
most of what language adds (Figure~\ref{fig:case-studies}f). Its
predictions show that this gain comes mainly from knowing when a storm
threatens rather than where it will strike
(Appendix~\ref{app:storm}). Ranked by its probability
of a major outage, \tlp{} places warning hours above quiet hours with an
AUROC of 0.794 with 4 to 64 rows, against 0.581 without the event text.
Within a warning, however, it barely separates the warned counties from
their matched unwarned counties, with an AUROC of 0.564, even though 83
of the 101 major outages occur in warned counties, as do all three in
the warning of Figure~\ref{fig:case-studies}d. In practice, the warning
as issued therefore lets a utility raise its readiness when a storm is
announced, without converting the text into features, and this benefit
is largest when the utility has few past records. Deciding which
counties to staff, by contrast, requires placing each county relative to
the towns and coordinates that the warning names. \tlp{} answers with a
class letter and no intermediate reasoning, and it makes this inference only weakly. Such predictions may
call for reasoning over the text before answering, which we leave to
future work.
\endgroup

\titlespacing*{\section}{0pc}{1.5ex plus4pt minus3pt}{5pt}\section{Conclusion}\titlespacing*{\section}{0pc}{3ex plus4pt minus3pt}{5pt}

In this work we introduce the Tabular-Language Predictor (\tlp{}), a multimodal LLM that
conditions its predictions jointly on labeled rows and their accompanying text. Our evaluation on 31 tables, ablations on 57 and timing profile support four conclusions. First, text and rows appear complementary, since \tlp{} gains
most where labeled rows are few and converges to its encoder as they
accumulate.
Second, this complementarity depends on meaning. The lead of \tlp{} lasts on
text-rich tables, and our semantic ablations trace it to the text,
as \tlp{} falls back to its encoder once names and text lose their
meaning. Third, joining the two models is not enough, as an untrained combination trails every trained one and tables without
meaning cannot train an LLM to use text. Fourth, because the labeled rows never enter the prompt as text, written knowledge can inform predictions at the
TFM scale. Our timing profile shows that \tlp{} reads tables that fill millions of tokens
as text and nears the latency of its TFM as rows grow. Advances in either model should carry over.

\textbf{Limitations.} \tlp{} predicts class labels only, not regression
targets or free text. It encodes one table at a time and does not model
relational databases. Wide tables still cost more, since each column adds text to
the prompt. Its predictions of unseen classes remain weak, since
a class absent from the rows is known only by its name and
description, which a 4B-parameter LLM recognizes poorly. Our evaluation
also had to supply its own context text, as existing suites lack it, and none of its tables has a notice that changes a
labeling rule.

\textbf{Future work.} \tlp{} points towards language models that predict from labeled
tables and the text that describes them. Regression would widen what \tlp{} predicts, and reasoning
before each answer would let it justify its predictions and relate per-query text to each row, as a storm warning requires. Relational encoders would carry \tlp{} from single tables to the linked tables of an organization. Larger LLMs
could join these tables with documents, images and time series in one
multimodal model. These directions need benchmarks that
pair tables with documented context, per-query text and changing rules, so
that joint reasoning over rows and text can be measured. With such
benchmarks, a model could be asked not only for a prediction but for the
reasoning behind it, from why a payment looks like fraud to how a new
policy changes the answer. 

\section*{Acknowledgements}
\addcontentsline{toc}{section}{Acknowledgements}
We would like to thank all members of the Kumo team at NVIDIA for their support and helpful comments.

\checkfloatsbeforereferences
\begingroup
\setlength{\bibsep}{1pt}
\begingroup\hypersetup{urlcolor=black}%
\bibliography{references}
\endgroup
\endgroup
\bibliographystyle{unsrtnat}

\clearpage
\appendix
\renewcommand{\topfraction}{0.9}
\renewcommand{\bottomfraction}{0.6}
\renewcommand{\textfraction}{0.07}
\startcontents[appendix]
\section*{Appendix Contents}
\titlecontents{asection}[1.8em]{\addvspace{5pt}\bfseries}{\contentslabel{1.8em}}{\hspace*{-1.8em}}{\hfill\contentspage}
\titlecontents{asubsection}[4.2em]{\addvspace{1pt}}{\contentslabel{2.4em}}{\hspace*{-2.4em}}{\titlerule*[0.6pc]{.}\contentspage}
\printcontents[appendix]{a}{1}{\setcounter{tocdepth}{2}}

\section{Implementation Details}
\label{app:architecture}

\subsection{Encoders, Projector and Soft Tokens}
\label{app:preprocessing}
\label{app:arch-details}
\textbf{Encoder preprocessing.}
Both in-context encoders fit their feature preprocessing on the labeled
context rows and apply it unchanged to the query rows, so that no query
sees another. We use the TabICLv2 release of February 12, 2026, which drops features
that are constant across the context. It also excludes query rows from
the keys and values of cross-row attention and from the statistics of
the column embeddings. Each of its views combines
untransformed and power-transformed features under a Latin feature
permutation, in a fixed order of normalization groups. Kumo Tabular follows its own preprocessing without random
sign flips or target transformations, and its views differ in
normalization and column order. Corpus preparation draws the requested
number of views $V_{\mathrm{req}}$ uniformly from 4 to 8, and evaluation
requests 8. Kumo Tabular builds all $V_{\mathrm{req}}$ views, whereas
TabICLv2 builds $V=\min(V_{\mathrm{req}},2F')$ views on a table with
$F'>0$ nonconstant features. Both encoders keep the prompt's class encoding in every view, while standalone TabICLv2 shuffles its classes.

\textbf{Projector and soft tokens.}
\label{app:soft-prompt}
The in-context projector maps the representation $\mathbf h$ of view
$v$ into the LLM embedding space as $\pi(\mathbf h,v)=g(\mathbf h)+\mathbf e_v$. Here $g$ is an MLP
shared across views, and $\mathbf e_v$ is one of $V_{\max}=8$ learned
view embeddings shared across queries and tables. The MLP has three
linear layers of widths $d_{\mathrm{enc}}\rightarrow4d_{\mathrm{enc}}
\rightarrow d_{\mathrm{LLM}}\rightarrow d_{\mathrm{LLM}}$, with GELU
activations after the first two. The soft tokens come from learned
inputs $\mU_{\mathrm T}\in\sR^{K_{\mathrm T}\times d_{\mathrm p}}$ and
$\mU_{\mathrm C}\in\sR^{K_{\mathrm C}\times d_{\mathrm p}}$, which two
prompt projectors map row by row into the LLM embedding space as
$\mP_{\mathrm T}=\pi_{\mathrm T}(\mU_{\mathrm T})$ and
$\mP_{\mathrm C}=\pi_{\mathrm C}(\mU_{\mathrm C})$. Each prompt
projector has two linear layers with a GELU between them and runs in
FP32 before a cast to the LLM's precision. Its inputs are initialized i.i.d. standard normal. Table tokens are shared across tables and column tokens across columns and tables, the target
included.%
Table~\ref{tab:parameters} gives both models' widths and parameter counts, with $K_{\mathrm T}=K_{\mathrm C}=4$ and
$d_{\mathrm p}=128$.

\textbf{LoRA.}
\label{app:lora-details}
LoRA replaces each adapted matrix $\mW$ by
$\mW+\frac{\alpha}{r}\mB\mA$, with learned factors $\mA$ and $\mB$ of
rank $r$ and a frozen $\mW$~\cite{hu2022lora}.
Table~\ref{tab:stage2-settings} lists the ranks and scales.
In TabICLv2, LoRA is applied to the packed query-key-value matrix
\texttt{in\_proj\_weight}, the output projection
\texttt{out\_proj.weight} and the feed-forward matrices
\texttt{linear1.weight} and \texttt{linear2.weight}. These matrices
occur in its column embedder, row interactor and in-context learner,
while its classification decoder is not adapted. In Kumo Tabular, LoRA is applied to
\texttt{attn.qkv\_lin.weight}, \texttt{attn.out\_lin.weight} and every
feed-forward weight of the transformer blocks in the row-embedding and
in-context stages. Each packed
query-key-value matrix receives one update. In Qwen3, LoRA is
applied to \texttt{\{q,k,v,o\}\_proj} and \texttt{\{gate,up,down\}\_proj}.
Nemotron has no \texttt{gate\_proj}, so LoRA is applied to its other six
projections and its Mamba input projection \texttt{in\_proj}. The
Mamba output projection is excluded, because its fused kernel reads the
weight directly and would bypass the adapter. TabICLv2 passes its
attention weights to a functional call as bare tensors, so encoder
adapters parametrize the weights and LLM adapters use PEFT. Biases,
normalization parameters, embeddings and output heads stay frozen.

\begin{table}[!ht]
\normalcolor
\centering\small
\caption{
\textbf{Trained parameter counts of \tlp{} models.}
Counts follow from the released configurations of TabICLv2, Kumo Tabular large, Qwen3-4B-Instruct-2507
and NVIDIA-Nemotron-3-Nano-4B, whose pretrained weights stay frozen and are excluded. The in-context projector
includes eight view embeddings, and each adapter count gives its LoRA rank and the matrices it adapts.}
\label{tab:parameters}
\begin{tabular}{@{}llr@{}}
\toprule
Module & Dimensions & Parameters \\
\midrule
\multicolumn{3}{@{}l}{\textit{\tlptabicl{}}} \\
Soft prompt inputs $\mU_{\mathrm T},\mU_{\mathrm C}$
& $2\times4\times128$ & 1,024 \\
Table prompt projector
& $128\rightarrow2560\rightarrow2560$ & 6,886,400 \\
Column prompt projector
& $128\rightarrow2560\rightarrow2560$ & 6,886,400 \\
In-context projector
& $512\rightarrow2048\rightarrow2560\rightarrow2560$ & 12,872,704 \\
Projectors and soft-prompt inputs
& & 26,646,528 \\
LLM adapters
& rank 8, 252 matrices in 36 layers
& 16,515,072 \\
TabICLv2 adapters
& rank 16, 84 matrices in 18 blocks
& 1,400,832 \\
Trainable total & & 44,562,432 \\
\midrule
\multicolumn{3}{@{}l}{\textit{\tlpkumo{}}} \\
Soft prompt inputs $\mU_{\mathrm T},\mU_{\mathrm C}$
& $2\times4\times128$ & 1,024 \\
Table prompt projector
& $128\rightarrow3136\rightarrow3136$ & 10,242,176 \\
Column prompt projector
& $128\rightarrow3136\rightarrow3136$ & 10,242,176 \\
In-context projector
& $1024\rightarrow4096\rightarrow3136\rightarrow3136$ & 26,909,312 \\
Projectors and soft-prompt inputs
& & 47,394,688 \\
LLM adapters
& rank 8, 71 matrices in 42 layers
& 8,527,104 \\
Kumo Tabular adapters
& rank 8, 168 matrices in 42 blocks
& 2,801,664 \\
Trainable total & & 58,723,456 \\
\bottomrule
\end{tabular}
\end{table}

\subsection{Prompt Construction and Scoring}
\label{app:prompt-layout}
\textbf{Prompt layout.}
\tlp{} receives each task (Eq.~\ref{eq:training-task}) as one prompt
that interleaves text with soft tokens. Besides the schema $S$, the
context text $W$ and the query's feature values, the prompt summarizes
the labeled context through its row count, its class frequencies and the
query's percentiles. Every prompt orders its parts as follows, and
Figure~\ref{fig:prompt-example} shows a complete prompt from a STRABLE table.
\begin{enumerate}
\setlength{\itemsep}{1pt}
\item The table text with its optional description, followed by the
shared table-token group $\mP_{\mathrm T}$.
\item The number of context rows and, for each column including the
target, its name, type and optional description, followed by the shared
column-token group $\mP_{\mathrm C}$.
\item Optional query-specific text, followed by the feature values of
the query and their percentiles within the labeled context.
\item The mapping from class labels to answer letters with the class
frequencies of the context, followed by the statistical-verdict line
that holds the in-context tokens and an instruction to apply any stated
change to the labeling rule.
\item The instruction to predict directly and the assistant's answer cue,
the target name followed by \texttt{=}.
\end{enumerate}

\textbf{Annotations and scoring.}
Each numerical query value carries its percentile among the finite
context values of its column, so that the LLM sees where the query lies whatever the
scale of the column. This percentile is the share of those values
strictly below the query value, rounded to an integer and clipped to 0
through 99. It is omitted for a nonfinite query value or a column
without finite context values. Numbers carry four significant digits,
and missing values appear as \texttt{?}. The model answers with one
letter and no reasoning trace, decoded at temperature zero over the
valid class letters. These letters' probabilities are renormalized to
sum to one.

\textbf{The textualized-rows baseline.}
Frozen LLM + textualized rows keeps this format, the class-letter
mapping, the context text and the instructions of \tlp{}. It replaces
the soft tokens with serialized rows, shuffled deterministically with
the target field last, and omits the statistical-verdict line.
Both methods compute percentiles without imputing missing
context values, so their query annotations are identical.

\begin{figure}[!tb]
\normalcolor
\centering
\includegraphics[width=\linewidth]{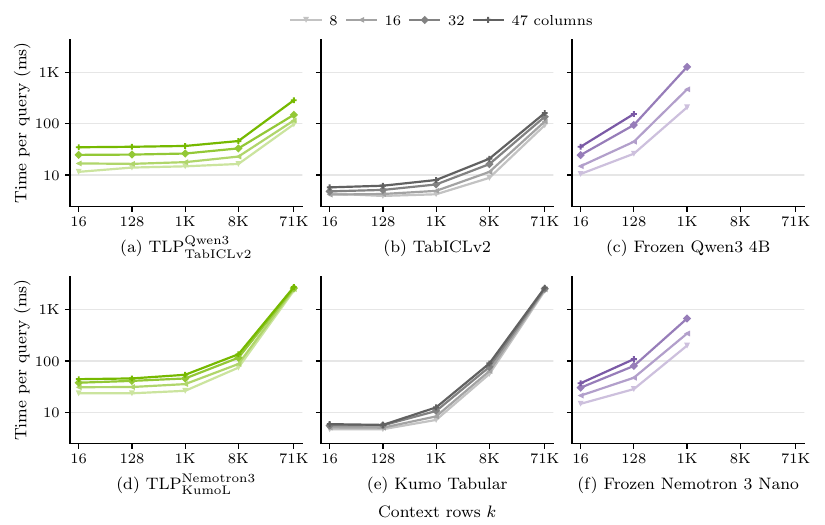}
\caption{\textbf{The time per query of both \tlp{} models follows that of
their TFMs as context rows grow, while the frozen LLMs' grows far faster.} Time per query on one A100 for
\texttt{Diabetes130US} at 8 to 47 columns,
darker for more, for \tlptabicl{} \textbf{(a-c)} and \tlpkumo{} \textbf{(d-f)} beside
their TFMs and frozen LLMs, which read the rows as text. The frozen LLMs' lines stop at their context windows, from 8,192 rows at up to 32 columns and 1,024 at 47, while
both \tlp{} models and their TFMs run at every size.}
\label{fig:inference-widths}
\end{figure}

\begin{figure}[!t]
\normalcolor
\centering
\fbox{\parbox{0.96\linewidth}{\footnotesize\ttfamily\frenchspacing\raggedright
\input{tables/prompt_strable.tex}}}
\caption{\textbf{A complete prediction prompt from STRABLE.} The
first test query of food-event, which labels FDA reports of adverse food
events by the highest level of care, at $k=32$ context rows and seed 0. \promptslot{T} marks the four table tokens, each
\promptslot{C} the four tokens of the column before it, and
\promptslot{V} the eight in-context tokens. These 48 soft tokens
accompany 647 text tokens. The query's class is \texttt{Visited Emergency
Room}, which the prompt maps to the answer letter \texttt{B}. \promptkey}
\label{fig:prompt-example}
\end{figure}

\keepwithnext{4\baselineskip}
\subsection{Sequence Length and Inference Cost}
\label{app:complexity}

\textbf{Sequence length.}
The labeled rows reach the LLM only through projected embeddings, whose number
does not grow with the context size $k$. With $C$ prompt columns
including the target, a query uses
$N_{\mathrm{cont}}=K_{\mathrm T}+CK_{\mathrm C}+V=4(C+1)+V$ embeddings,
with $V\leq8$. The text around them changes with $k$ only through the
tokens of the row count, the class frequencies and the query
annotations. A prompt that serializes the rows instead grows as
$L_0+kC\bar\ell$, where $L_0$ is the length of its other text and
$\bar\ell$ the token length of one column entry. Its dense attention
thus grows quadratically in $k$ and its cache linearly. Serialized as
the frozen LLM reads them, the 71,418 context rows of the timing profile
take 21,223,934 tokens of Qwen3 4B, 81 times its 262,144-token window,
whereas \tlptabicl{} passes its LLM at most 204 additional tokens. This
argument concerns the LLM alone, since the encoder still scales with the
context.

\textbf{Timing protocol.}
We time calls of 100 test queries on one A100 80 GB, with each method
run as in the benchmark and given the 100 queries at once. \tlp{} and
the frozen LLM send their prompts together to a vLLM engine with
continuous batching, and each TFM scores the rows in one pass.
\tlptabicl{} serves its Qwen LLM with merged adapters and adds the
TabICLv2 adapters to the weights in each forward pass. Its encoder
shares the GPU with a bfloat16 vLLM engine that reserves 65\% of memory
and allows 262,144 tokens. The frozen Qwen LLM runs with the same
settings in a separate process, since the two engines do not fit on one
GPU. TabICLv2 uses eight estimators and Kumo Tabular eight views. \tlpkumo{} and Kumo
Tabular are timed together with the engine at 40\%, so that the per-cell
embeddings of \tlpkumo{} fit for the full pool. After one warm-up call, we clear
the prefix cache before every timed call and report the median of three.

\textbf{Profiled table.}
The profile uses \texttt{Diabetes130US}, the table with the most context
cells. Its context grows eightfold from 16 rows to 8,192 rows and then to
the full pool of 71,418 rows under a split with 100 test rows. At each
size we keep all 47 columns and the first 8, 16 and 32 columns of one
seeded permutation in source order. Every width keeps
its column notes and the same sampled context
(Figure~\ref{fig:inference-widths}).
Figure~\ref{fig:overview} reads this profile at 32 columns, the widest
at which both frozen LLMs reach 1,024 rows.

\textbf{Cost relative to the TFM.} The LLM adds a nearly fixed cost per query, so \tlp{}
nears its TFM's latency as rows grow. With 71,418 rows,
\tlptabicl{} takes 1.04 to 1.09 times TabICLv2's time at 8 to 32 columns
and \tlpkumo{} 1.01 to 1.03 times Kumo Tabular's at 8 to 47 columns,
against 3 to 8 times with 16 rows.

\textbf{Wide schemas remain costly.}
Unlike the soft-token count, the schema text grows with every column.
With 16 context rows, widening the table from 8 to 47 columns raises the
time per query of \tlptabicl{} from 12 to 35~ms
(Figure~\ref{fig:inference-widths}a). Its prompt grows from 1,036 to
2,608 tokens, about 40 tokens per column.

\section{Synthetic Training Corpus}
\label{app:corpus}

\subsection{RandomSCM Tables}
\label{app:randomscm}
\textbf{Widths and targets.}
RandomSCM tables span a wider range of widths than WorldSCM tables,
whose schemas hold at most 34 predictors. The corpus recipe proposes
11,600 tables with 3 to 48 columns and 3,000 with 48 to 512, the target
included, each width a rounded log-uniform draw within its range. The
prior of PluRel then draws an SCM of that width, which fixes the graph,
the hidden variables, the marginal distributions, the noise, the
categorical variables and the missingness. Its edge functions take
linear, lookup, matrix, nearest-prototype, MLP, tree, Fourier or
quadratic forms. The target is a categorical variable, preferably one
with parents, whose missing values are removed, and a draw without any
categorical variable is retried. All columns, the target included, are
named \texttt{col0}, \texttt{col1} and so on, so every RandomSCM table
poses a classification task whose only source of information is its
labeled rows.

\subsection{Authoring and Validation of WorldSCM Schemas}
\label{app:corpus-schemas}
\label{app:worldscm-specification}
\label{app:worldscm-authoring}
A WorldSCM schema couples a description of a domain to a generative
model. Its semantic part names the record population and the target and
gives the meaning, units, range and categories of each field. Its SCM
part defines observed and hidden variables, a directed acyclic graph,
the signs, strengths and forms of their relationships, and the marginal
distributions and observation effects. A written rationale ties these
choices to the domain. Prompts show only the field descriptions,
and the numerical parameters stay in the generator.

\textbf{Catalog.}
The catalog holds 5,790 schemas, 2,030 binary and 3,760 multiclass,
with 3 to 34 observed predictors before realization and admission. A
taxonomy by recording organization and row entity, informed by ISIC,
ICD-11, ACM CCS and
COFOG~\cite{unsd2023isic,who2022icd11,acm2012ccs,unsd1999cofog}, groups
them into 19 sectors, 61 divisions and 153 groups
(Table~\ref{tab:worldscm-sectors}).

\begin{table}[!t]
\normalcolor
\centering\footnotesize
\caption{\textbf{WorldSCM catalog by sector.} Number and share of the 5,790
schemas in each sector.}
\label{tab:worldscm-sectors}
% Generated from the validated catalog and taxonomy registry by build_worldscm_figure.py.
\setlength{\tabcolsep}{4pt}
\begin{tabularx}{\linewidth}{@{}>{\hsize=1.14\hsize}Xrr@{\hspace{1em}}>{\hsize=0.86\hsize}Xrr@{}}
\toprule
Sector & Schemas & \% & Sector & Schemas & \% \\
\midrule
Manufacturing & 570 & 9.8 & Finance and insurance & 252 & 4.4 \\
Trade, hospitality and consumer services & 555 & 9.6 & Energy, mining and utilities & 250 & 4.3 \\
Health and social care & 475 & 8.2 & Justice, defence and public safety & 244 & 4.2 \\
Population and society & 436 & 7.5 & Education and learning & 237 & 4.1 \\
Computing and telecommunications & 333 & 5.8 & Life sciences & 227 & 3.9 \\
Business and professional services & 328 & 5.7 & Government and public administration & 219 & 3.8 \\
Environment and earth sciences & 299 & 5.2 & Sports, games and recreation & 207 & 3.6 \\
Agriculture, forestry and fishing & 296 & 5.1 & Construction and real estate & 164 & 2.8 \\
Media, arts and culture & 283 & 4.9 & Transport and logistics & 145 & 2.5 \\
Physical sciences, chemistry and measurement & 270 & 4.7 &  & &  \\
\bottomrule
\end{tabularx}

\end{table}

\textbf{Authoring rules.}
Each schema describes a record that an organization keeps about one
entity, with its own fields, units and codes
(Figure~\ref{fig:worldscm-dag}). Its base rates and marginals
approximate aggregates from named publishers, and the
card-authorization schema, for instance, derives its 0.2\% fraud rate
from UK Finance and the Federal Reserve Payments Study. Its target is
an event or decision that the process records, never a measurement cut
into bins. No schema copies the columns, coding or target of a public
dataset.%

\textbf{Authoring by agents.}
LLM agents write and check the schemas one sector at a time. A plan
lists the records of a sector in batches of about six, and each batch
becomes one prompt with the schema model, the rules and
the records. The author agent may read one example catalog file and no
other, so that column vocabulary does not spread between files. Every
schema must then pass a gate that validates and realizes it. The gate
requires a target of two to ten classes with nonuniform shares of at
least 0.2\%, all present in a sampled table, and no duplicate in the
catalog.
Read-only reviewer agents judge each file against the real process and
flag any number off by more than a factor of two, and fix agents revise
the flagged schemas and rerun the gate. A sector is merged into the catalog once its
schemas pass the gate and the difficulty screen below, the repository's
tests pass and we have reviewed the whole sector.

\textbf{Difficulty screen.}
A gradient-boosting classifier trained on 512 rows of one realization
and tested on 256 more flags tasks that are nearly trivial or
uninformative. A mean one-vs-rest AUROC at most 0.55 or at least 0.995
triggers revision. Because the screen uses one synthetic
realization, it does not validate the difficulty of the real problem.
These checks guide revision without certifying each schema, and a
static audit still flags at least one authoring issue in each of 2,115 structurally valid catalog schemas.

\subsection{Realization of WorldSCM Schemas}
\label{app:worldscm-design}
A schema fixes the meaning of its variables and its structural
assumptions, a realization samples numerical parameters within those
assumptions, and row draws generate records from the realized model.
One schema can therefore supply several prediction tasks as well as the
independent studies behind its study findings.

\textbf{Mechanisms and observations.}
Each non-derived node $v$ draws a latent value and observes it through
a map,
\begin{equation}
 z_v=F_v(\{z_u:u\in\mathrm{pa}(v)\},\epsilon_v,\eta_v),
 \qquad x_v=R_v(z_v,\mathcal Z),
 \label{eq:world-scm}
\end{equation}
where $\eta_v$ holds the realized parameters and $\mathcal Z$ is the
current row draw. Root values are standard Gaussian. Parent effects can
be nonlinear, depend on categories and interact, and they combine
additively, multiplicatively or through thresholds. Targets come from
latent intervals or an argmax over class scores. Noise is Gaussian,
Laplace, Student-$t$ or signed gamma, with Gumbel noise for argmax
targets. The observation map gives latent values their units or
categories and adds rounding, censoring, excess zeros and missingness,
which may depend on covariates or on the value itself. Numerical
rendering can depend on statistics of $\mathcal Z$, and category
cutoffs and argmax class biases are calibrated once per realization.
Hidden variables stay unobserved, and derived fields apply authored
formulas after the observation effects, propagating missing inputs.

\begin{figure}[!t]
\centering
\input{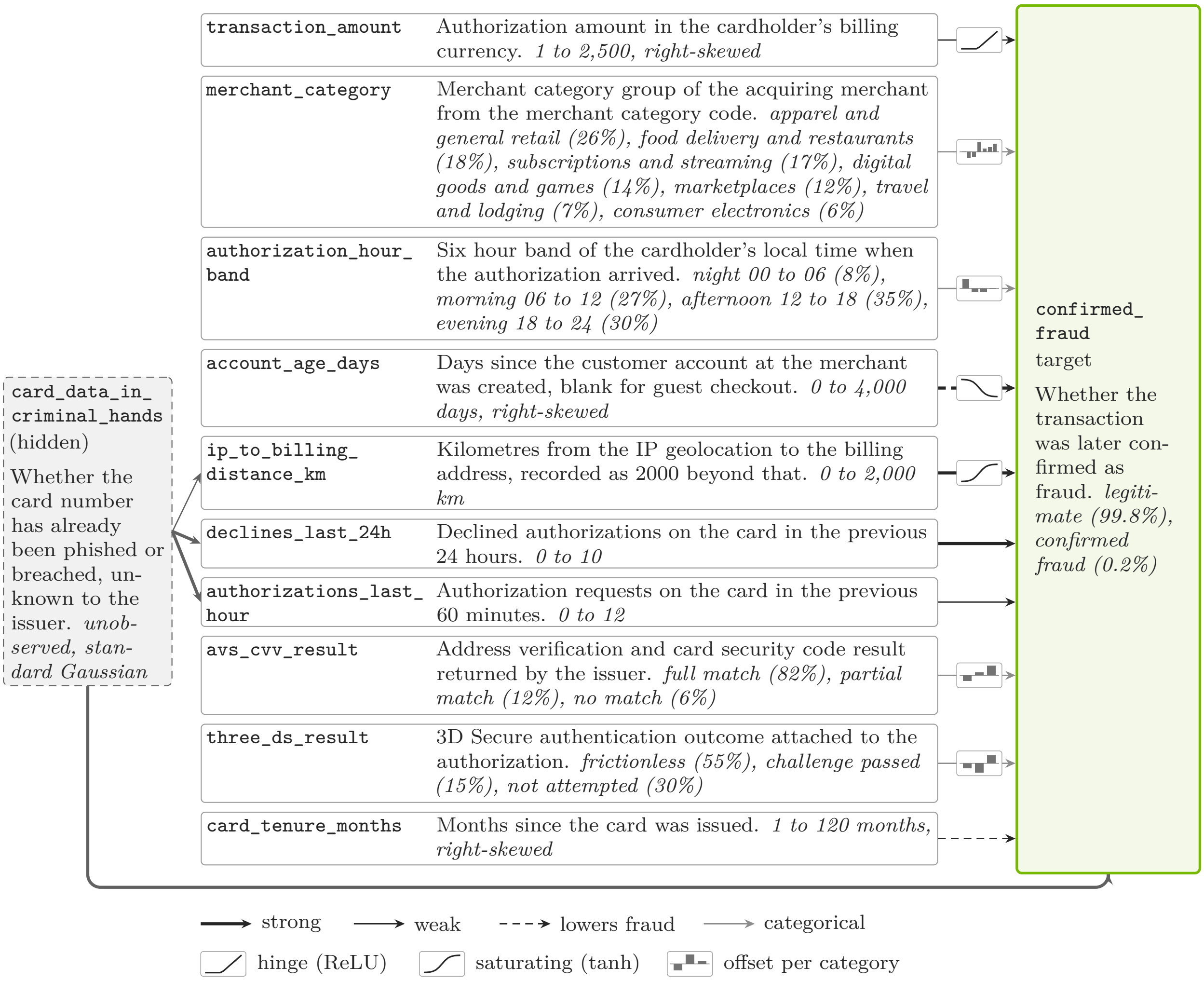}
\caption{\textbf{One WorldSCM schema in full.} The
card-authorization schema of Figure~\ref{fig:stage2-recipe}. Each card
gives a field's meaning, which prompts can show the model, and its
authored values or range in italics. Every observed field has an edge
to the target, and a hidden cause raises three fields and the target.
Edge width gives the strength class, a dashed edge lowers the target,
and a glyph draws an edge's mechanism, while unmarked edges are linear.
The target's equation also holds the product of the amount and the
distance.}
\label{fig:worldscm-dag}
\end{figure}

\textbf{From qualitative assumptions to numbers.}
A schema fixes the sign, strength class and shape of each edge, and each
realization draws the numbers. Strong edges get magnitudes from 1.6 to
3.0 and weak ones from 0.4 to 1.4. Hinge and saturating edges apply a
ReLU or a $\tanh$ to the latent value of the parent, and categorical
offsets are scaled by a factor from 0.7 to 1.6. Product terms get
weights from 0.8 to 2.5, and medium noise has a standard deviation from
0.5 to 1.0. In the schema of Figure~\ref{fig:worldscm-dag}, a hidden
cause raises three fields and the target, so these fields are partial
proxies. Two observation effects are cruder than the field descriptions
say. The distance is scaled onto its range, so its cap at 2,000~km
never binds. The zeros of the velocity counts fall on random rows
after the target is computed, so they carry no information about it.

\textbf{Variation across realizations.}
Tables of one schema differ in coefficients, noise and category shares.
For authored shares $\vp$ over $M$ categories, we draw
$\widetilde\vp\sim\operatorname{Dirichlet}(100\vp)$, floor every
component at $\min(0.04,0.25/M)$ and renormalize, which raises rare
classes above their authored frequency. Target-noise multipliers are
drawn from $\{0.1,0.25,1,2\}$ with probabilities
$\{0.20,0.30,0.35,0.15\}$ for targets with at most four classes, and
from $\{0.1,0.25,1\}$ with probabilities $\{0.50,0.35,0.15\}$
for targets with more classes.

\textbf{Grouped rows.}
In 15\% of WorldSCM tables, the rows are repeated observations of
entities such as patients, sites or machines, so that TLP also meets
rows that are not independent. Each such table draws a median number of
rows per entity log-uniformly from 2 to 32, and entity sizes spread
log-normally around it. With equal probability, the entity fixes either
the target and all its ancestors or only some root causes. In the first
case, the numerical columns of an entity vary only through measurement
noise, whose standard deviation is 0.05 to 0.5 times that of the
column. In the second, each unrecorded root becomes an entity cause
with probability 0.7 and each recorded one with probability 0.3, so the
target can still differ between the rows of one entity. Two independent
coins of probability 0.5 add an entity-ID column and a weak unrecorded
entity effect on the target and on about half of the numerical
features. Unless the text level shows only the column names, one sentence of the
table description states this grouping of rows.

\keepwithnext{6\baselineskip}
\subsection{Context Text, Notices and Paired Tables}
\label{app:corpus-authoring}
\textbf{Text levels.}
A WorldSCM table receives one of the four levels of context text of Section~\ref{sec:training-text}. Their probabilities are 0.25
for names alone, 0.15 for column notes, 0.25 for the schema
description and 0.35 for the study findings. The levels change only the text, while
RandomSCM tables keep their generated names.

\textbf{Study findings.}
The study findings describe the population of a schema from simulations
separate from its prediction tables. For each schema, we pool four
realizations of 2,048 rows without the target-noise scaling and share
perturbation of training, after converting numerical features to
percentiles within each realization. The pooled study reports class
frequencies, the share of target entropy that each feature
explains, typical values and class frequencies within categories.
Writer agents combine these summaries with schema metadata into a table
description and column notes. Automated checks enforce column coverage
and reject numerals absent from the source brief. A review checks
that the findings neither present the role of a variable in the
graph as its measured importance nor draw interactions or certainty
about one query from marginal summaries.

\textbf{Notices.}
\label{app:corpus-labeling}
Notices are proposed for WorldSCM tables only, never for RandomSCM
tables or paired tables. A table receives a swap notice with
probability 0.20 and otherwise a threshold notice with probability
0.25. A threshold notice assigns one of two classes by whether a
numerical feature of the query exceeds a percentile of the context,
drawn from 30 to 70. A quarter of these notice slots, about one
WorldSCM table in ten, carry a structured policy instead, drawn from
three families with weights 0.4, 0.4 and 0.2 over those feasible. A
multiclass policy maps three or four quantile bands of a numerical
column, or three or four levels of a categorical one, to distinct
classes. A scoped policy permutes two to four classes cyclically where
one condition holds, a categorical level or a side of a numerical
median. A compound policy joins two such conditions by all or any and
may add an exception that keeps the old class. The context keeps its
recorded labels while the query answer applies the
notice to the unmasked values, and finite paraphrase templates express
each notice.

\textbf{Paired tables.}
A WorldSCM table without grouped rows receives a paired table with
probability 0.25. Its labeling rule comes from a separate calibration draw of 4,096 rows of the same
population. A numerical feature without missing values is cut at a
percentile from 30 to 70, leaving at least 20\% of the rows on each
side, and two classes of the table label the two sides. Each row breaks
the rule with probability 0, 0.1 or 0.2, chosen uniformly per table. The
paired table keeps the split and the views of its source but carries
no notice. It relabels every context and query row, so its task is binary,
and it is rejected if its context lacks either class.

\textbf{Study reports.}
The text of a paired table reports an independent study instead of stating the
rule. A second draw of 1,024 rows is labeled by the rule with its
noise. For each side of the cutoff, the report gives the observed
cases in each class, and it also counts the records without the
deciding feature. The paired table shows the schema description,
the study-findings column notes and a sentence saying that the current
records describe the current setting. The report goes into the query or
the table description with equal probability. Because
the calibration and study rows are separate draws, no context or query
label enters the text.

\textbf{Adverse studies.}
One in ten paired tables with a study receives an adverse report instead, so
that TLP also meets studies it should discount. A third report only 12
rows. Another third attribute it to earlier
procedures or a different setting, whose rule reverses the two classes
with probability 0.5 and redraws its strength, while the
paired table keeps the true rule. The last third replace the counts with an
irrelevant administrative fact.

\keepwithnext{6\baselineskip}
\subsection{Corpus Partitioning, Sampling and Trimming}
\label{app:corpus-preparation}
\textbf{Partitioning.}
Every table proposal is assigned to training or validation before its
examples are generated. The recipe proposes eight realizations per
WorldSCM schema, and seed zero holds out 3\% of each source. WorldSCM is
split by schema, so no realization of a held-out schema enters
training. This leaves 174 held-out schemas and 348 and 90 held-out
RandomSCM proposals in the two width ranges.

\textbf{Contexts and queries.}
Every context contains all classes of its task. Its size is a rounded
log-uniform draw within one of four bands. The band of 2 to 64 rows is
chosen with probability 0.4, and those of 64 to 512, 512 to 2,048 and
2,048 to 8,192 rows with 0.2 each. These bands carry 8, 8, 16 and 32 queries per table, and
the lower bound of each draw is at least the class count. For $k$
context rows and $Q$ queries, we shuffle $\max(512,k+Q)$ population
rows, reserve the first row of each class for the context and fill the
rest of the context from the next rows. Because these reservations can
use up rare classes early in the shuffled frame, the queries are the
last $Q$ unused rows rather than the rows that follow the context. In a
replay of 3,000 planned tables, query class frequencies stay within
0.96 to 1.03 times the population frequencies. A table with grouped
rows enlarges its frame by 256 entities and draws its context and its
queries from disjoint entities.

\textbf{Covariate shift and admission.}
A WorldSCM proposal uses shifted queries with probability 0.15. It then
draws $\max(512,k+6Q)$ rows, selects the context and takes as queries
the $Q$ unused rows with the largest absolute standardized values of
one numerical predictor. Admission requires all classes present, at
most ten classes, a varying context predictor and queries that
TabICLv2 can score, and shifted proposals must also pass the
checks of the shift sampler. Failed WorldSCM proposals are skipped, and
RandomSCM ones are retried.

\textbf{Masked features.}
To expose TLP to mostly missing columns, up to a quarter of all tables,
of both sources and paired tables included, mask one feature. Two coins
of probability 0.5 select a table, and one feature that varies in the
context then loses its values in 80\% or 95\% of the context and query
rows. No column that a notice, a paired rule or a study uses is masked.
The prompt and the encoder see the same masked values.

\textbf{Trimming and size.}
A training table leaves the corpus if its longest
prompt exceeds 12,455 Qwen3 chat tokens or its views, rows and columns
exceed 12 million cells, while the validation split stays whole.
Training then holds 68,153 tables and validation 2,109. For
\tlpkumo{}, a view over 262,144 cells keeps only its earlier context
rows, in training and in evaluation alike, which shortens 673 training
and 26 validation tables.

\section{Alignment Training Procedure}
\label{app:optimization}
\begin{table}[!t]
\centering\small
\caption{\textbf{Alignment settings of both \tlp{} models.} A setting that spans both columns is shared.}
\label{tab:stage2-settings}
\begin{tabularx}{\linewidth}{@{}lXX@{}}
\toprule
Setting & \tlptabicl{} & \tlpkumo{} \\
\midrule
Frozen LLM, bfloat16 & Qwen3-4B-Instruct-2507 & NVIDIA-Nemotron-3-Nano-4B \\
Frozen in-context encoder & TabICLv2 & Kumo Tabular large \\
Encoder precision & Float16, recomputed in bfloat16 & FP32 \\
Encoder adapters & LoRA rank 16, $\alpha=32$, no dropout & LoRA rank 8, $\alpha=16$, no dropout \\
LLM adapters & \multicolumn{2}{c}{LoRA rank 8, $\alpha=16$, no dropout} \\
Trained weights & \multicolumn{2}{c}{FP32, under bfloat16 autocast} \\
Steps and hardware & \multicolumn{2}{c}{10,000 on eight 80 GB GPUs} \\
Tables per step & \multicolumn{2}{c}{32, four per GPU, with 8 to 32 queries each} \\
Query chunks & \multicolumn{2}{c}{At most 8 queries, sized against an 8,192-token target} \\
Optimizer & \multicolumn{2}{c}{AdamW, $(\beta_1,\beta_2)=(0.9,0.999)$, $\epsilon=10^{-8}$, weight decay 0.01 on all trained weights} \\
Learning rates & \multicolumn{2}{c}{$10^{-4}$ for the projectors and soft-prompt inputs, $10^{-5}$ for all adapters} \\
Schedule & \multicolumn{2}{c}{300 steps of linear warmup, then cosine decay to zero, gradient norm clipped at 1.0} \\
Checkpoint & \multicolumn{2}{c}{The final one, at step 10,000} \\
\bottomrule
\end{tabularx}
\end{table}

\textbf{Loss and batching.}
Every prompt position, the answer cue included, is masked from the loss
of Equation~\ref{eq:tlp-sft}, and chunk and table losses are weighted by
their query counts.
Context and query rows, column order, class letters, view count and
wording are fixed when the corpus is built. Queries form chunks of up to
eight, sized from the first query's prompt length against an
8,192-token target.

\textbf{Shared-prefix forward pass.}
The queries of a table share a long prefix of schema text and soft
tokens. As in prefix sharing for preference
optimization~\cite{wang2024prefixsharing}, each chunk runs its longest
common prefix through the LLM once and continues the padded suffixes
from the repeated cache. The cache stays in the computation graph, so
suffix losses backpropagate through the prefix. Because the prefix pass
must return this cache, activation checkpointing is disabled in the
LLM. For Nemotron, the suffix pass
assigns the cached convolution and state-space states of the Mamba
layers anew rather than in place, so the gradient reaches the prefix.

\textbf{Kernels.}
Liger Kernel~\cite{hsu2025ligerkernel} fuses the normalization, rotary
and SwiGLU layers of Qwen3, and for both LLMs it computes the
cross-entropy only at supervised positions. We disable the cuDNN
attention backend because its per-shape execution-plan cache grows host
memory at every step.

\textbf{Encoder gradients.}
We train the encoder adapters with gradient
caching~\cite{gao2021gradcache}, so the encoder's graph is never kept
across chunks. A first pass computes the embeddings of a table without
autograd, and the LLM accumulates gradients on detached copies across
chunks. A second pass then recomputes the token-producing modules with
autograd and backpropagates these gradients to the projectors, the
soft-prompt inputs and the encoder adapters. TabICLv2 runs the first
pass in float16 and the second under bfloat16 autocast, whereas Kumo
Tabular runs both in FP32. Both encoders recompute block
activations in the backward pass.

\textbf{Schedule and checkpoint.}
The 10,000 updates make 320,000 table visits, about 4.7 passes over the
68,153 training tables. Every 500 updates, we evaluate on 192 validation
tables and their paired tables only to monitor training. All reported
results use the final checkpoint, never one selected on the reported
benchmarks.

\section{Evaluation Protocol}
\label{app:datasets}

\subsection{Dataset Selection and Splits}

\textbf{Tables.}
We evaluate the 57 classification tables of
Table~\ref{tab:benchmark-tables}, each with at most eight classes
and at most 100 feature columns: 25 from TabArena, 10 from
BeyondArena and 22 from STRABLE.
TabArena and BeyondArena contribute the rows
exposed by their first released task split, and STRABLE is read at
revision \texttt{335c0a77595d4a9ddd86f46dc9c3b414f63a09a8}. The main
evaluation of Section~\ref{sec:context-sizes} uses the 31 tables whose
context pool exceeds 8,192 rows, 22 binary and 9 multiclass. The ablations of
Section~\ref{sec:ablations-all} add the 26 tables whose pool exceeds
1,024 but not 8,192 rows, for 38 binary and 19 multiclass tables in all.
The prompt ablation of Section~\ref{sec:semantics} instead uses 25
STRABLE tables of an earlier recipe, the 22 above together with Financial product
complaint, Kickstarter projects and Lending club loan.

\textbf{Split.}
Each table has one split, \texttt{s0}, requesting a test set and a disjoint
tuning set of $\min(1{,}000,\lfloor n/3\rfloor)$ rows each. IID splits
are class stratified, grouped splits move whole groups, and temporal
splits take the latest exposed rows as queries.
Tuning rows rejoin the context pool for the final evaluation, whereas
test rows never do. The pool holds at most 100,000 rows unless whole
groups exceed that limit.

\textbf{Contexts.}
Context sizes $k$ are powers of two from the class count, rounded up to
a power of two, to the pool size. They stop at 8,192 rows for the main
evaluation and at 1,024 for the 26 tables added by the ablations. For
each $k$, rounded class-proportional quotas reserve at least one row per
class, taking any excess from the largest quotas and filling any deficit
from the classes with the most remaining rows. Seeds 0, 1 and 2 sample
without replacement, after which the source-row order is restored.
Duplicate feature vectors and identifier-like fields are kept, so the
context and the queries can share feature vectors.

\subsection{Construction of Context Text}
\label{app:context-text}

\textbf{Sources and rules.}
Beyond the description and feature notes of
Section~\ref{sec:protocol}, most texts add a gloss for every class
(Figure~\ref{fig:prompt-example}). The suite's metadata (BeyondArena's
curation records, TabArena's curated metadata and STRABLE's
preprocessing scripts) points to each table's documents, and every claim in
a sourced text traces to them. The texts state the target coding
exactly, as checked against the suite's curation. Numbers may convey
definitions, external thresholds, findings from other populations and
the unconditional base rate. Class-conditional findings on the table's
own records or a superset of them appear only qualitatively, since as
numbers they would act as a model fitted on our test rows. Such findings
include class means, group outcome rates and learned thresholds, and no
text names a labeled row.
The 31 texts of the main evaluation cite their sources, and their
description, notes and class glosses hold 273 to 1,542 words (median
732).

\textbf{Selection.}
We wrote several versions of each table text and selected among them
on the tuning queries of split \texttt{s0}, with context drawn from the
pool alone, so that selection never scored a test query. Scoring used
a \tlp{} checkpoint trained on a previous corpus with a frozen
Qwen3 4B, at $k=128$ (64 or 32 for smaller tuning contexts) with
three seeds. Selection used error, one minus AUROC with one-vs-rest
averaging on multiclass tables. The version with the lowest error was
kept, and any version that broke a rule was withdrawn. Because \tlp{} selected the texts, they may favor it over the LLM
baseline and the pipelines that read them.

\textbf{Another table's text.}
In this control of Section~\ref{sec:semantics}, each STRABLE table
reads the text of another with the same problem type. A seeded cycle over
32 STRABLE tables assigns the texts, so no table reads its own. The
description is read whole, and notes and class glosses only where their
keys match the table's columns and classes. On the 25 ablation tables, only 2 of 474 notes and 1 of 71 class names match,
and the text read averages 55\% of the characters of the table's own, so
the control also changes coverage and length.

\begingroup
\footnotesize
\captionsetup{font=normalsize}
\setlength{\LTcapwidth}{\linewidth}
\setlength{\tabcolsep}{4pt}
\begin{longtable}{@{\extracolsep{\fill}}lrrrrr@{}}
\caption{\textbf{The benchmark's tables.} Every table of
split \texttt{s0} by suite, with its features (target excluded),
classes, source rows, query rows and the largest context size $k$
evaluated, which is 8,192 for the 31 tables of the main evaluation.
Binary tables come first within each suite, followed by multiclass
tables.}
\label{tab:benchmark-tables}\\
\toprule
Dataset & Features & Classes & Rows & Query rows & Largest $k$ \\
\midrule
\endfirsthead
\multicolumn{6}{@{}l}{\normalsize\emph{Table~\ref*{tab:benchmark-tables}, continued}} \\
\toprule
Dataset & Features & Classes & Rows & Query rows & Largest $k$ \\
\midrule
\endhead
\bottomrule
\endfoot
% Generated by build_dataset_table.py from the source tables through the benchmark's seeded split.
\multicolumn{6}{@{}l}{\emph{TabArena}} \\
Amazon employee access & 9 & 2 & 32,769 & 1,000 & 8,192 \\
Bank customer churn & 10 & 2 & 10,000 & 1,000 & 8,192 \\
Diabetes 130-US hospitals & 47 & 2 & 71,518 & 1,000 & 8,192 \\
E-commerce shipping & 10 & 2 & 10,999 & 1,000 & 8,192 \\
Give Me Some Credit & 10 & 2 & 150,000 & 1,000 & 8,192 \\
Data-scientist job change & 12 & 2 & 19,158 & 1,000 & 8,192 \\
Good customer & 13 & 2 & 1,723 & 574 & 1,024 \\
Marketing campaign & 25 & 2 & 2,240 & 746 & 1,024 \\
NATICUSdroid & 86 & 2 & 7,491 & 1,000 & 1,024 \\
Bank marketing & 13 & 2 & 45,211 & 1,000 & 8,192 \\
Churn & 19 & 2 & 5,000 & 1,000 & 1,024 \\
COIL 2000 & 85 & 2 & 9,822 & 1,000 & 8,192 \\
Credit-card default & 23 & 2 & 30,000 & 1,000 & 8,192 \\
Airline satisfaction & 21 & 2 & 129,880 & 1,000 & 8,192 \\
Hazelnut spread contaminant detection & 30 & 2 & 2,400 & 800 & 1,024 \\
HELOC & 23 & 2 & 10,459 & 1,000 & 8,192 \\
In-vehicle coupon & 24 & 2 & 12,684 & 1,000 & 8,192 \\
JM1 & 21 & 2 & 10,885 & 1,000 & 8,192 \\
Online shopping intention & 17 & 2 & 12,330 & 1,000 & 8,192 \\
Polish bankruptcy & 64 & 2 & 5,910 & 1,000 & 1,024 \\
Seismic bumps & 15 & 2 & 2,584 & 861 & 1,024 \\
Taiwanese bankruptcy & 94 & 2 & 6,819 & 1,000 & 1,024 \\
SDSS17 & 11 & 3 & 78,053 & 1,000 & 8,192 \\
Splice & 60 & 3 & 3,190 & 1,000 & 1,024 \\
Student dropout & 36 & 3 & 4,424 & 1,000 & 1,024 \\
\addlinespace
\multicolumn{6}{@{}l}{\emph{BeyondArena}} \\
EMSCAD & 17 & 2 & 17,460 & 1,000 & 8,192 \\
Home-equity default & 12 & 2 & 5,708 & 1,000 & 1,024 \\
Hotel booking demand & 31 & 2 & 69,762 & 1,000 & 8,192 \\
Iranian churn & 13 & 2 & 2,850 & 950 & 1,024 \\
Kick & 32 & 2 & 72,713 & 1,000 & 8,192 \\
Sepsis survival & 3 & 2 & 110,204 & 1,000 & 8,192 \\
Thyroid discordance & 26 & 2 & 3,711 & 1,000 & 1,024 \\
Cardiotocography & 23 & 3 & 2,126 & 712 & 1,024 \\
Consumer complaints & 12 & 3 & 1,226,140 & 1,000 & 8,192 \\
Ghana indigenous rainfall & 10 & 4 & 10,928 & 1,000 & 8,192 \\
\addlinespace
\multicolumn{6}{@{}l}{\emph{STRABLE}} \\
Cohort default rate & 13 & 2 & 4,700 & 1,000 & 1,024 \\
COVID-19 serology & 10 & 2 & 13,420 & 1,000 & 8,192 \\
Device PMA & 19 & 2 & 54,636 & 1,000 & 8,192 \\
Drugs@FDA & 7 & 2 & 27,075 & 1,000 & 8,192 \\
Medicines & 25 & 2 & 2,559 & 853 & 1,024 \\
Orphan designations & 9 & 2 & 3,083 & 1,000 & 1,024 \\
OSHA accidents & 26 & 2 & 4,847 & 1,000 & 1,024 \\
Prepaid financial product & 12 & 2 & 3,336 & 1,000 & 1,024 \\
RAPEX notifications & 25 & 2 & 42,186 & 1,000 & 8,192 \\
Chocolate bar ratings & 8 & 5 & 2,789 & 929 & 1,024 \\
Cosmetic event & 12 & 3 & 75,000 & 1,000 & 8,192 \\
Device classification & 9 & 3 & 6,522 & 1,000 & 1,024 \\
Drug enforcement & 41 & 3 & 4,504 & 1,000 & 1,024 \\
Food enforcement & 21 & 3 & 7,654 & 1,000 & 1,024 \\
Food event & 8 & 3 & 23,713 & 1,000 & 8,192 \\
Historical earthquakes & 61 & 4 & 3,998 & 1,000 & 1,024 \\
Michelin ratings & 17 & 5 & 18,839 & 1,000 & 8,192 \\
Mobile home parks & 25 & 3 & 56,094 & 1,000 & 8,192 \\
Paediatric investigation plan & 15 & 4 & 3,056 & 1,000 & 1,024 \\
Ramen ratings & 4 & 6 & 5,006 & 1,000 & 1,024 \\
RASFF window & 13 & 6 & 25,702 & 1,000 & 8,192 \\
Transmission lines & 10 & 3 & 75,000 & 1,000 & 8,192 \\
 
\end{longtable}
\endgroup

\subsection{Evaluation Metrics}
\label{app:metrics}

\textbf{Scores.}
Binary AUROC scores the probability of the positive class and counts
each tied pair as half. TLP's probabilities take few distinct values, so
such ties are common. The prompt ablation reports one-vs-rest AUROC on
multiclass tables, the unweighted mean of each class's
AUROC against all others. Each method's score is averaged over the three seeds, then over tables with
equal weight, without imputing missing sizes.

\textbf{Context limit.}
The frozen LLMs that read rows as text drop a table and context size
whenever a seed's prompt exceeds the 262,144-token window. On the 31
tables of the main evaluation, this removes 84 of 392 pairs for Qwen3
4B and 87 for Nemotron 3 Nano 4B, all at 512 rows or more on 30 tables.

\keepwithnext{5\baselineskip}
\section{Detailed Results}
\label{app:grids}

\subsection{Performance by Table Characteristics}
\label{app:traits}

\begin{figure}[!t]
\centering
\includegraphics[width=\linewidth]{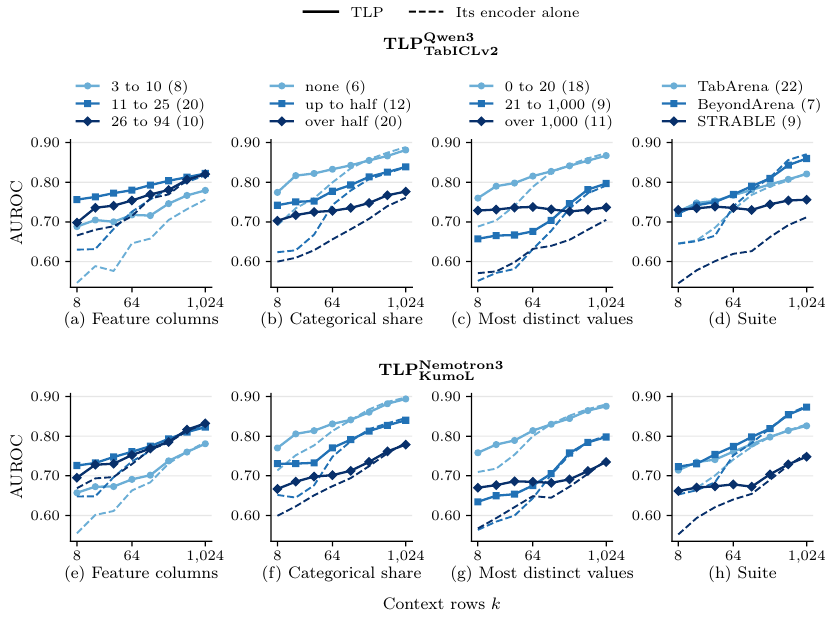}
\caption{\textbf{The lead of \tlp{} over its encoder lasts
longest where the encoder is weakest.} Mean AUROC of \tlp{} (solid) and
its encoder alone (dashed) on the 38 binary tables, for \tlptabicl{} \textbf{(a-d)} and \tlpkumo{} \textbf{(e-h)}, grouped by
feature columns, the share of them that are categorical (non-numeric), the most
distinct values in a categorical column and suite. Darker groups have
larger values.}
\label{fig:trait-gain-curves}
\end{figure}

\textbf{Grouping by table traits.}
To find where the lead of \tlp{} over its encoder lasts, we group the 38
binary tables by four traits (Figure~\ref{fig:trait-gain-curves}). Each
\tlp{} model is compared with its encoder alone from 8 to 1,024 rows, the
sizes every table has.
A column counts as categorical when it is non-numeric, holding text,
categories or dates. Three traits describe the columns, namely their
number, the share that are categorical and the most distinct values of
such a column over the context pool. The fourth
trait is the suite. We leave out the 19 multiclass tables, since they
would form groups too small to compare.

\textbf{\tlptabicl{}.}
We find that \tlptabicl{} gains most on narrow tables when rows are few.
At 8 rows, it leads TabICLv2 in every group, by up to 0.185 AUROC on
STRABLE. Its lead is 0.142 on tables with 3 to 10 features but only 0.032
on those with 26 to 94. The lead fades as rows accumulate, and at 1,024 rows it
exceeds 0.02 only on narrow tables (0.023), on tables with a categorical
column of more than 1,000 distinct values (0.031) and on STRABLE
(0.044). The last two groups largely coincide, since 8 of the 11 tables
with such a column come from STRABLE, so these traits cannot separate a
table's content from its suite. This lead thus appears to last where
many distinct strings carry meaning that TabICLv2 cannot extract.

\textbf{\tlpkumo{}.}
With an encoder that handles these tables, the lead fades everywhere.
\tlpkumo{} leads Kumo Tabular large by 0.026 to 0.109 AUROC at 8 rows,
most on STRABLE (0.109) and on tables with a column of more than 1,000
distinct values (0.103). By 1,024 rows, it is never above Kumo alone
and at most 0.008 below it in any group. On STRABLE at 1,024 rows, Kumo
alone reaches 0.756 AUROC against 0.712 for TabICLv2, while \tlptabicl{}
and \tlpkumo{} end close together at 0.756 and 0.748. We conclude that
the text makes up for what an encoder misses, so its lasting value
depends on the encoder.

\begin{figure}[!t]
\normalcolor
\centering
\includegraphics[width=\linewidth]{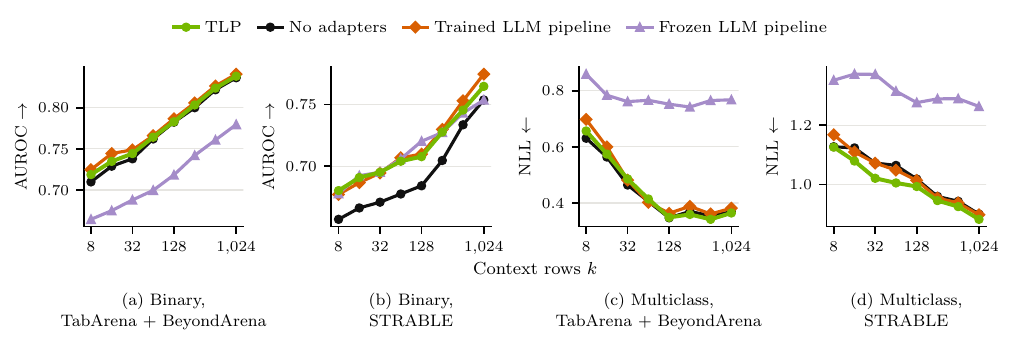}
\caption{\textbf{Architecture ablations of \tlpkumo{}.}
Lines show \tlp{} and its three simplified variants. Panels
show mean AUROC on binary tables \textbf{(a, b)} and mean NLL on multiclass tables
\textbf{(c, d)}, on TabArena and BeyondArena \textbf{(a, c)} and on STRABLE \textbf{(b, d)}.}
\label{fig:ablation-kumo}
\end{figure}

\subsection{Ablations with \tlpkumo{}}
\label{app:ablation-kumo}

\begin{wrapfigure}{r}{0.38\linewidth}
\vspace{-22pt}
\normalcolor
\centering
\includegraphics[width=\linewidth]{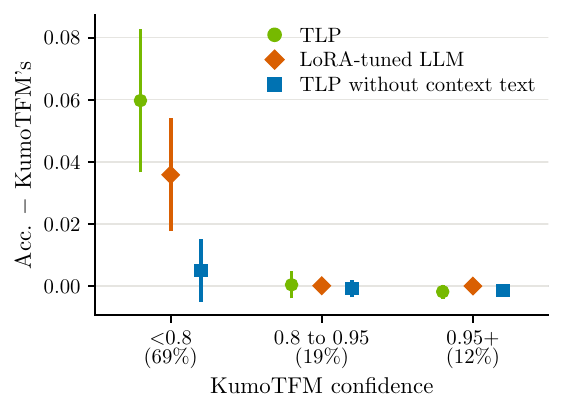}
\vspace{-22pt}
\caption{\textbf{Overrides of uncertain Kumo Tabular verdicts raise
accuracy on STRABLE.} Accuracy gain over Kumo Tabular at 128 to 1,024 rows,
by top-class probability, for \tlpkumo{}.}
\label{fig:why-kumo}
\vspace{-20pt}
\end{wrapfigure}
\textbf{Architecture.}
Figure~\ref{fig:ablation-kumo} repeats the architecture ablation of
Section~\ref{sec:ablation} with \tlpkumo{}, on the same tables, context
sizes and simplified variants. The ordering of the variants is less clear
than for \tlptabicl{}. Once again, the \tlp{} model is the only 
consistently-top model, with the frozen baseline noticeably underperforming
all other baselines. As for \tlptabicl{}, the benefit
of adapters is largest on STRABLE (here, multiclass) as the LLM
is more likely to override the TFM's judgement.

\textbf{Overrides.}
Figure~\ref{fig:why-kumo} repeats the analysis of
Section~\ref{sec:why} on 22 STRABLE tables with Kumo Tabular as the base verdict. At 128 to
1,024 context rows, 69\% of STRABLE rows have a top-class probability of
Kumo Tabular below 0.8. These results are consistent with the observations on \tlptabicl{} in Section~\ref{sec:ablation}. \tlp{} is likely to override the
Kumo Tabular prediction, but reliable overrides need the context text.

\subsection{Results on Individual Datasets}
\label{app:every-table}

\begin{figure}[p]
\normalcolor
\centering
\includegraphics[width=\linewidth]{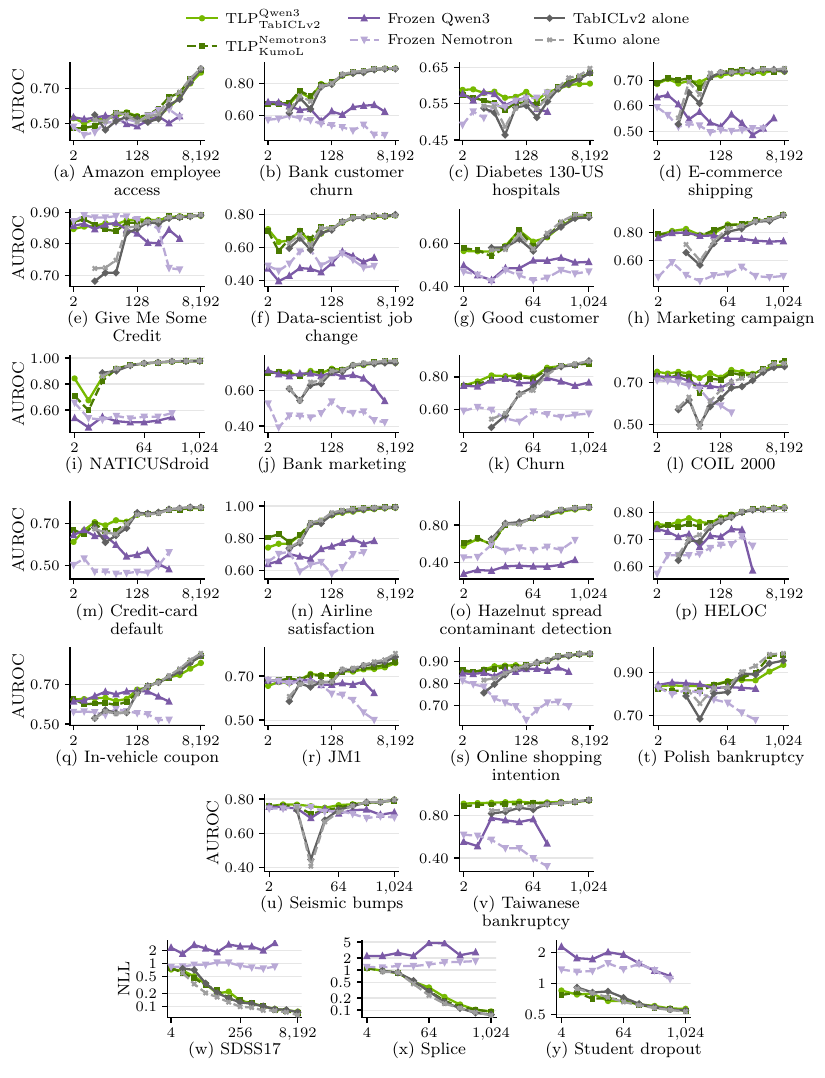}
\caption{\textbf{Every TabArena table by context size.}
Binary tables \textbf{(a-v)} show AUROC and multiclass tables \textbf{(w-y)} show NLL
on a log scale, for both \tlp{} models, their encoders and their
frozen LLMs.}
\label{fig:datasets-tabarena}
\end{figure}

\begin{figure}[!b]
\normalcolor
\centering
\includegraphics[width=\linewidth]{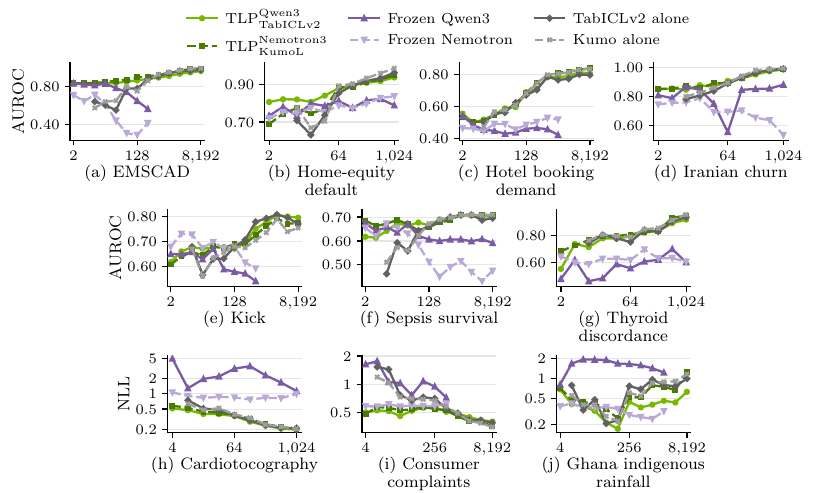}
\caption{\textbf{Every BeyondArena table by context size.}
Binary tables \textbf{(a-g)} show AUROC and multiclass ones \textbf{(h-j)} show NLL
on a log scale, for both \tlp{} models, their encoders and their
frozen LLMs.}
\label{fig:datasets-beyondarena}
\end{figure}

\begin{figure}[p]
\normalcolor
\centering
\includegraphics[width=\linewidth]{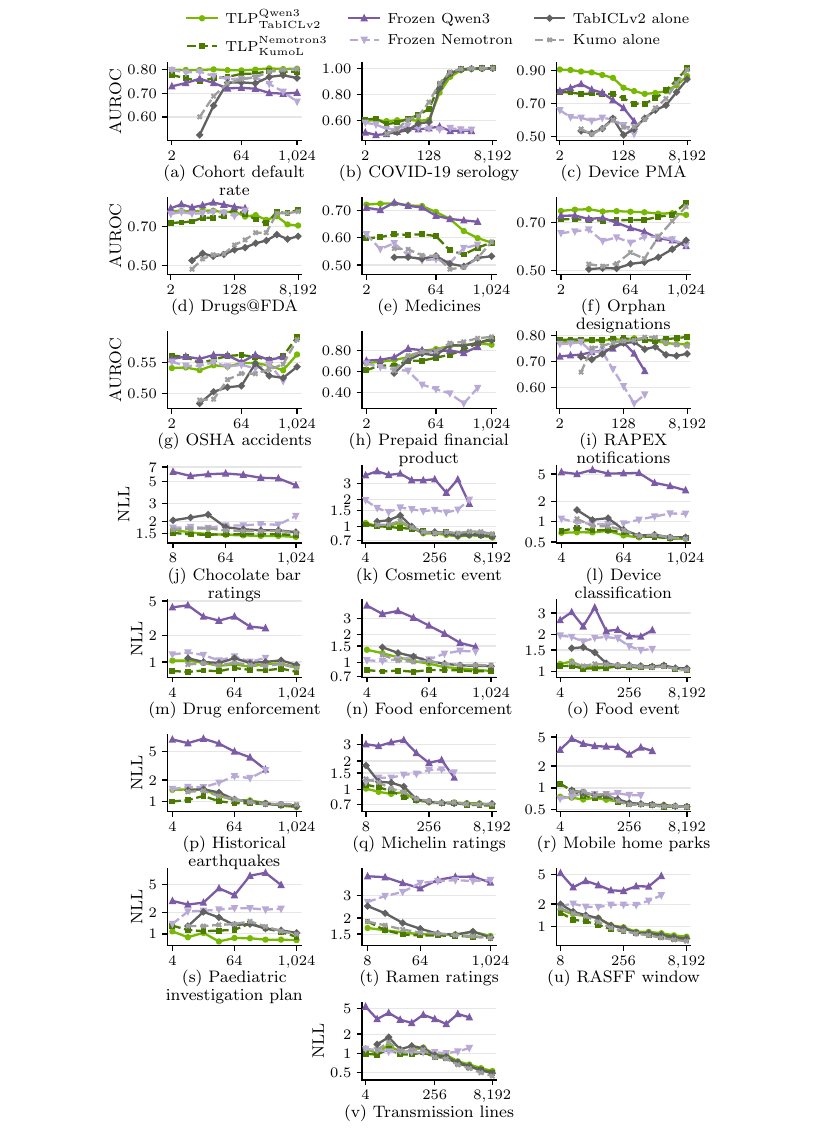}
\caption{\textbf{Every STRABLE table by context size.}
Binary tables \textbf{(a-i)} show AUROC and multiclass tables \textbf{(j-v)} show NLL
on a log scale, for both \tlp{} models, their encoders and their
frozen LLMs.}
\label{fig:datasets-strable}
\end{figure}

Figures~\ref{fig:datasets-tabarena} to~\ref{fig:datasets-strable} show
every evaluation table on its own grid of context sizes. Each panel draws
the two \tlp{} models of Figure~\ref{fig:overview}, their encoders alone
from 8 rows and their frozen LLMs reading the rows as text. The scores
are those of Section~\ref{sec:protocol}, and a frozen LLM's line stops
where a seed's prompt exceeds its 262,144-token window
(Appendix~\ref{app:metrics}). Multiclass panels use a logarithmic scale,
because the NLL of the frozen LLMs is often several times that of
\tlp{}. Every point is the mean over three seeds, drawn without an
interval.

\section{Prediction on Unseen Classes}
\label{app:gzsl}

% Requires \usepackage{subcaption} and \usepackage{graphicx}.
% Panels are drawn at their printed size (2.8in x 1.32in, inside 0.48\textwidth boxes) with the same fonts as the
% other paper figures (cmr10, 7.5pt ticks, 8pt labels): do not add width= or scale= to \includegraphics.
% Each panel has a 0.42in left margin (y label + ticks) and 0.05in right margin, so the subcaption margin
% {0.37in,0pt} centres the subcaption under the plot area rather than under the whole panel.
\begin{figure}[t]
  \centering
  \captionsetup[subfigure]{margin={0.37in,0pt},justification=centering}
  \includegraphics{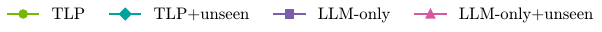}\\[2pt]
  \begin{subfigure}[t]{0.48\textwidth}\centering
    \includegraphics{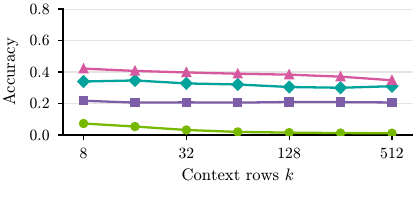}
    \caption{Unseen-class accuracy ($\uparrow$)}\label{fig:unseen-gzsl-a}
  \end{subfigure}\hfill
  \begin{subfigure}[t]{0.48\textwidth}\centering
    \includegraphics{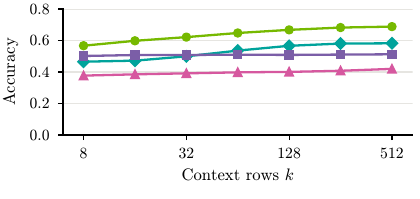}
    \caption{Seen-class accuracy ($\uparrow$)}\label{fig:unseen-gzsl-b}
  \end{subfigure}
  \caption{\textbf{Unseen-class and seen-class accuracy by context size.} One or two classes are
held out of context, and each model is scored on its own predictions among all
classes, on the 25 tables of Figure~\ref{fig:case-studies}b.}
  \label{fig:unseen-gzsl}
\end{figure}

\textbf{Further results \& discussion}.
We supplement AUSUC (Figure~\ref{fig:case-studies}b) with additional metrics in accordance with GZSL literature \cite{chao2016empirical,xian2019zero} in Figure~\ref{fig:unseen-gzsl}. Unseen-class (Figure~\ref{fig:unseen-gzsl}a) and seen-class (Figure~\ref{fig:unseen-gzsl}b) accuracy is averaged per-class accuracy on unseen classes $U$ and seen classes $S$ respectively, out of all classes $C = U\cup S$. All metrics are computed per held-out class(es) and seed, and then averaged over the 25 benchmark tables with $\geq 3$ classes. Both metrics are scored at each model's predictions, without
the penalty on seen-class scores that calibrated stacking~\cite{chao2016empirical} tunes on
validation data. Therefore, they reflect how a model balances seen and unseen classes
out of the box, whereas AUSUC (Figure~\ref{fig:case-studies}b) is independent of the balance.

From Figure~\ref{fig:unseen-gzsl}a, we see that training \tlp{} with unseen examples approaches the unseen-class accuracy of the LLM trained on the same, but does not reach it at any context size. The unseen accuracy of the LLM itself is low (35--42\%), and hence we do not claim that any variant of \tlp{} is yet a strong GZSL predictor. Using a larger, stronger zero-shot LLM to improve unseen accuracy is a promising direction for future work. In Figure~\ref{fig:unseen-gzsl}b, we observe that training \tlp{} with unseen examples lowers seen-class accuracy when unseen classes are among the options; this is expected for GZSL-trained models since their variants trained on seen-only classes almost never predict unseen classes; the same effect can be observed in the LLM-only models. Unlike the LLM-only models, \tlp{} improves its seen accuracy improves with more context. We note that our training recipe for unseen examples is na\"ive; we remove the classes from the input table but do not adapt the prompt beyond stating that the classes are missing from context. Adapting training examples by providing additional context in the prompt for unseen classes is another direction for future work.

\begingroup
\section{Power Outage Prediction from Storm Warnings}
\label{app:storm}

\textbf{Rows.}
The table pairs every warned county with a comparable county outside
the warning, so that the event text must locate the storm. Each county
that a severe thunderstorm or tornado warning covers contributes a row
at the warning's issuance. Its match, the county of the same state with
the most similar number of customers and no warning within six hours,
contributes another.
Every warned test county has such a match. At quiet hours, groups of
four counties with no warning within twelve hours contribute rows, and
nothing in a row says which kind it is. The label counts customers
rather than their share, so it keeps the county's size and the text
alone cannot judge it. Counties with fewer than 2,000 customers or
fewer than 30 days of nonzero outage readings over 2024 and 2025 are excluded from the table.

\textbf{Features and split.}
The 16 features give what an operator knows about the county at that
moment. They are its name and state, customers, population and land
area, its current and 24-hour peak outages, and its outage record over
the previous 30 days with its days of record. The others are
the warnings that covered it in the previous year, how often and how
strongly it lost power after them, and the hour, month and weekday. The
context pool is a label-blind sample of warnings with their matched
counties and quiet groups. The test set is sampled the same way from 161
warnings and 40 quiet hours between June 1 and December 28, 2025. It
holds 101 major, 167 minor and 692 none outcomes. The table and its build
script are released with our code.

\textbf{Event text.}
Each test row's event text is its query description. For a warning, the
text is the warning as issued by the National Weather Service and
archived by the Iowa Environmental Mesonet~\cite{iemWarnings}. Its
county list is removed, and every county name is replaced by a placeholder. At most
twelve storm reports of the Storm Prediction Center~\cite{spcReports}
follow, from the previous three hours and within 150 km of a warned
county's centroid. For a quiet hour, the text states that no warning is
in effect and lists any reports near the group's counties. The texts run
from 289 to 3,935 characters, so linking one to a row requires knowing
which towns and coordinates lie in or near the county
(Figure~\ref{fig:storm-prompt}). The table's world knowledge holds a
description with the prediction instruction and one note per column and
per class, identical for every row and method.

\begin{figure}[!t]
\normalcolor
\centering\footnotesize
\setlength{\tabcolsep}{4pt}
\begin{tabular}{@{}lllll@{}}
\toprule
& Query & \multicolumn{3}{c}{Context rows, one per class} \\
\cmidrule(l){3-5}
\input{tables/storm_task_rows.tex} 
\bottomrule
\end{tabular}
\par\medskip
\fbox{\parbox{0.96\linewidth}{\footnotesize\ttfamily\frenchspacing\raggedright\color{promptrow}
\input{tables/storm_event_text.tex}}}
\caption{\textbf{One prediction task from the storm-outage
table.} Top, the query, Loudoun County, Virginia, at the warning of
Figure~\ref{fig:case-studies}d, beside one context row per class from seed 0's eight-row context, with its label as a question mark. Bottom, its event text, with [...] for paragraphs not shown. Colors follow Figure~\ref{fig:prompt-example}.}
\label{fig:storm-prompt}
\end{figure}

\textbf{Methods and protocol.}
The protocol follows the benchmark (Section~\ref{sec:experiments}),
with macro one-vs-rest AUROC as the score. The \tlp{} model here
pairs TabICLv2 with Qwen3 4B as \tlptabicl{} does, but it was trained
for 7,000 steps on a corpus without the grouped rows, studies,
structured policies and masked features of Appendix~\ref{app:corpus}.
The trained pipeline reads TabICLv2's class probabilities as text in
place of embeddings, with rank-22 LLM adapters trained on the same
corpus. The frozen LLM is the textualized-rows baseline of
Section~\ref{sec:context-sizes} and reads the context rows as
\texttt{name=value} lines, and TabICLv2 uses eight estimators. Both
text-reading baselines receive the same event text. \tlp{} without knowledge reads neither the world
knowledge nor the event text. At each context size and seed, all
methods share one class-stratified sample of the pool with at least one
row per class. Macro one-vs-rest AUROC is averaged over seeds and then
over a band's context sizes (Table~\ref{tab:storm-bands}). Rows of one
event share one text, so intervals are 95\% percentile intervals over
2,000 resamples of whole events, paired across methods for each difference.

\begin{table}[!ht]
\normalcolor
\centering\small
\caption{\textbf{Mean macro AUROC on the storm-outage
table by band of context sizes.} ``No text'' is \tlp{} with world
knowledge but no event text, and n/a marks the frozen LLM's
overflowing prompts.}
\label{tab:storm-bands}
\begin{tabular}{@{}lcccccc@{}}
\toprule
Context rows & \tlp{} & No text & \tlp{}, no knowledge & Trained pipeline & Frozen LLM & TabICLv2 \\
\midrule
4 to 64 & 0.746 & 0.689 & 0.668 & 0.723 & 0.664 & 0.609 \\
128 to 1,024 & 0.759 & 0.740 & 0.733 & 0.750 & 0.643 & 0.732 \\
2,048 to 8,192 & 0.761 & 0.748 & 0.747 & 0.756 & n/a & 0.751 \\
 
\bottomrule
\end{tabular}
\end{table}

\begin{figure}[!t]%
\centering
\includegraphics[width=\linewidth]{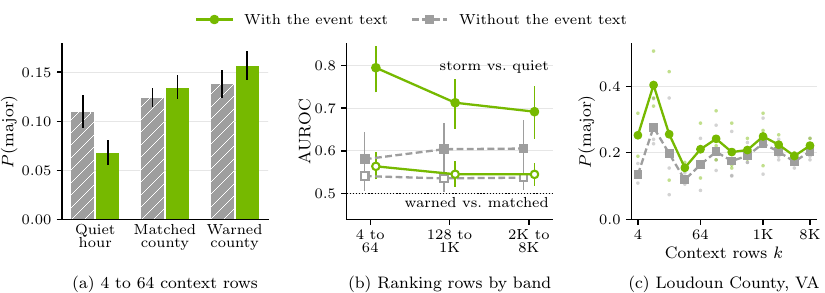}
\caption{\textbf{The event text conveys when a storm threatens but barely where it strikes.} \tlp{}'s
probability of a major outage with the event text (green) and without it (gray). \textbf{(a)} Mean probability at quiet
hours, in matched counties outside the warning and in warned counties, over 4 to 64 context rows. \textbf{(b)} Binary AUROC
of this probability for ranking rows at warnings above rows at quiet hours (filled markers) and warned counties above
their matched counties (open markers). The dotted line marks chance. \textbf{(c)} The probability for Loudoun
County, which had a major outage at the warning of Figure~\ref{fig:case-studies}d, as the mean over three seeds with
each seed as a point. Error bars are 95\% intervals over 2,000 resamples of whole events.}
\label{fig:storm-text-roles}
\end{figure}

\textbf{What the event text changes.}
Comparing \tlp{}'s probability of a major outage with and without the event text, we find that the text mainly
conveys when a storm threatens (Figure~\ref{fig:storm-text-roles}). With 4 to 64 context rows, the text lowers this
probability at quiet hours from 0.109 to 0.067 and raises it in warned counties from 0.138 to 0.156. For Loudoun
County, which had a major outage at the warning of Figure~\ref{fig:case-studies}d, the text raises the probability
at all 12 context sizes. \tlp{} thus ranks the rows at warnings above the 160 rows at quiet hours with a higher AUROC
than without the text in every band. Its ranking of the 400 warned counties above their 400 matched counties,
however, stays between 0.536 and 0.564 with or without the text. These two groups hold 100 of the 101 major
outages, 83 in warned and 17 in matched counties. Separating warned from
matched counties may require reasoning about where the warned places lie before answering.

\endgroup

\end{document}